\documentclass[10pt,twocolumn,letterpaper]{article}

\usepackage[pagenumbers]{cvpr}
\usepackage{amsmath,amssymb,mathtools}
\usepackage{booktabs,multirow,makecell,tabularx}
\usepackage{graphicx}
\usepackage{microtype}
\usepackage{xspace}
\usepackage{enumitem}
\usepackage{cuted}
\usepackage{stfloats}
\usepackage{placeins}
\usepackage{currfile}
\usepackage{caption}
\usepackage{tikz}
\usetikzlibrary{arrows.meta,positioning,fit,backgrounds}

\newcommand{\method}{LinearEWM\xspace}
\newcommand{\urae}{URAE\xspace}

\newcommand{\rape}{RPE\xspace}
\newcommand{\mvplucker}{Multiview Pl\"ucker\xspace}

\newcommand{\R}{\mathbb{R}}

\setlist[itemize]{leftmargin=*,nosep}
\setlist[enumerate]{leftmargin=*,nosep}
\renewcommand{\paragraph}[1]{\vspace{0.35em}\noindent\textbf{#1.}}

\usepackage{etoolbox}
\AtEndEnvironment{figure}{\vspace{-10pt}}
\AtEndEnvironment{figure*}{\vspace{-10pt}}

\definecolor{cvprblue}{rgb}{0.21,0.49,0.74}
\usepackage[unicode,breaklinks,colorlinks,allcolors=cvprblue]{hyperref}
\hypersetup{
  pdftitle={LinearEWM: Linear-Time Action-Conditioned Embodied World Model as Robot Simulator}
}

\title{LinearEWM: Linear-Time Action-Conditioned Embodied World Model\\as Robot Simulator}
\author{%
  {\normalsize Hongyu Yan\textsuperscript{1,3,4},
  Jiahang Cao\textsuperscript{2,3,4},
  Bin Li\textsuperscript{3},
  Hang Lai\textsuperscript{3,4},
  Hangjun Ye\textsuperscript{3,4},
  Tao Kong\textsuperscript{3,4},
  Xinghang Li\textsuperscript{3,4\ensuremath{\dagger}},
  Yadong Mu\textsuperscript{1\ensuremath{\dagger}}}\\[0.25em]
  {\small
  \textsuperscript{1}Peking University \quad
  \textsuperscript{2}Shanghai Jiao Tong University \quad
  \textsuperscript{3}Xiaomi Corporation}\\[0.1em]
  {\small\textsuperscript{4}Beijing Key Laboratory of Intelligent Driving Foundation Models and Simulation\quad \footnotesize\textsuperscript{\ensuremath{\dagger}}Corresponding authors}%
}
\hypersetup{
  pdfauthor={Hongyu Yan, Jiahang Cao, Bin Li, Hang Lai, Hangjun Ye, Tao Kong, Xinghang Li, Yadong Mu}
}

\date{}

\begin{document}

\maketitle

\begin{figure*}[t]
  \centering
  \includegraphics[width=\textwidth]{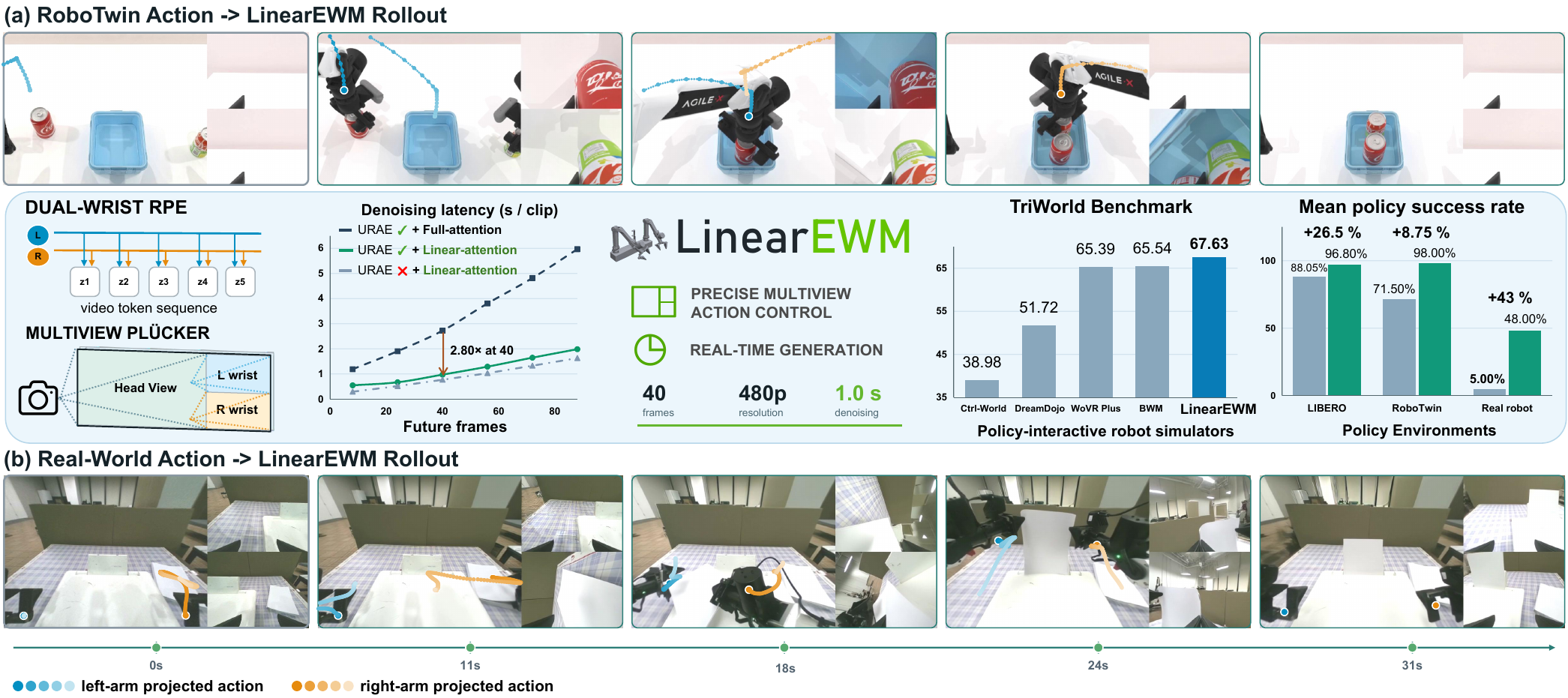}
  \caption{\textbf{Linear-time action-conditioned world simulation.}
  Given one observation and a policy action sequence, LinearEWM predicts
  synchronized tri-view futures in RoboTwin (a) and with $\pi_{0.5}$ (b),
  returning generated observations to the policy for closed-loop interaction.  Colored dots mark projected left- and
  right-arm actions. 
  RPE and Multiview Pl\"ucker encode robot motion and head/wrist camera
  geometry. The center summarizes latency, official TriWorldBench video
  quality~\cite{triworldleaderboard}, and policy success: LinearEWM achieves
  state-of-the-art video quality and improves policies in LIBERO, RoboTwin,
  and physical-robot experiments.}
  \label{fig:teaser}
\end{figure*}
\begin{abstract}
Robot policy learning requires extensive interaction, yet exploration on
physical hardware is costly and poses safety risks. A substantial sim-to-real
gap limits the transfer of policies trained in physics-based simulators.
To address these challenges, we introduce \method, a video world model that
acts as a fast, closed-loop simulator for robot manipulation. Given a
sequence of end-effector poses and gripper states, it predicts what the head
camera and the two wrist cameras
will see next.
Our robot action positional embedding (\rape) encodes dual-wrist poses using per-token ray-coordinate transforms with linear complexity.
\mvplucker encodes robot actions as dense ray fields aligned with the head
and wrist views and injects the resulting features as per-token residuals.
Together, these encodings form Unified Robot Action Encoding
(\urae), a lightweight adapter ($\sim$0.2$\times$ the backbone parameters) that
conditions a pretrained video transformer on robot actions.
By combining the hybrid-attention Sana Video 2.0 backbone with four-step
distillation, \method generates 40 frames at 480p in about 1\,s on a
single RTX 4090.
On the official TriWorldBench benchmark for video generation quality, \method
achieves the state-of-the-art score.
We also validate \method as a simulator for improving downstream robot
policies. Policies trained on its generated videos gain 26.5 points on RoboTwin (from 71.5\% to 98.0\%) and 8.7 points on LIBERO (from 88.1\% to 96.8\%) over their SFT baselines.
Finally, real-robot experiments show that a policy trained on \method
rollouts achieves improvements comparable to one trained on real-robot data.
\end{abstract}

\section{Introduction}
\label{sec:intro}

Robot policy learning needs a large amount of interaction. Collecting it on
physical hardware is slow, costly, and risky, while policies trained in
physics-based simulators must overcome a sim-to-real gap. Action-conditioned
video models offer another option: they predict what a robot would see after
it executes a proposed action. Because modern policies already act on images,
such a model can serve as a visual simulator without reproducing a full
physics engine. The policy proposes an action, receives the predicted images,
and acts again. We introduce \method, a video world model that provides this
closed-loop interface for bimanual manipulation
(Fig.~\ref{fig:teaser}). Given end-effector poses and gripper
states, it predicts synchronized views from the head camera and both wrist
cameras for the policy's next decision.

Building such a simulator raises two problems. The first is keeping three
views consistent. The head camera shows the whole scene, while the two wrist
cameras move with the arms and show contacts that the head camera may miss.
Each arm action changes both the scene and the pose of one wrist
camera. Camera-control methods such as CameraCtrl II~\cite{he2025cameractrl2},
UCPE~\cite{zhang2026ucpe}, and SANA-WM~\cite{zhu2026sanawm} control a single
moving camera with Pl\"ucker rays or relative ray geometry, and
LingBot-World~\cite{gao2026lingbotworld} supports camera control in open-world
scenes. Embodied world models such as BWM~\cite{bwm2026},
WoVR~\cite{jiang2026wovr}, DreamDojo~\cite{gao2026dreamdojo}, and
ABot-PhysWorld~\cite{chen2026abotphysworld} condition on robot actions, but
they do not explicitly tie each arm's motion to its wrist camera while keeping
all three views synchronized. The second problem is speed and accuracy. A
policy queries the simulator after every action, so slow generation makes
closed-loop experiments impractical, and wrong action outcomes make policy
training and comparison unreliable. Yet world models for policy learning are
often judged only by video metrics or imagined
rewards~\cite{jiang2026wovr,zhu2026wmpo}, and direct comparisons between
policies trained on generated and on real robot videos remain
rare~\cite{wang2026interactive}.

\method solves the first problem with an efficient way to condition on
actions and the second with a fast video backbone. Its Unified Robot Action
Encoding (\urae) is a lightweight adapter, with about $0.2\times$ as many
parameters as the backbone, that conditions a pretrained video transformer on
robot actions without adding video tokens. \urae encodes actions at two time
scales. \rape uses one pose per latent and ties each arm's motion to its
wrist-camera geometry through per-token ray-coordinate transforms with linear
complexity. \mvplucker computes dense camera rays for the head and both wrist
views in every video frame and adds them to the tokens as residuals, so the
motion inside each compressed latent is kept. Together, the two paths keep
the three views consistent with the arm motion without lengthening the
sequence. To keep closed-loop queries fast, we build on the hybrid-attention
Sana Video 2.0 backbone~\cite{chen2026sana}, in which most blocks use linear
attention and periodic softmax blocks mix information globally.
With four-step distillation, \method generates a 40-frame 480p clip
in about 1\,s on a single RTX 4090.

We evaluate \method both as a video model and as a simulator for policy
learning. On the official TriWorldBench test set, it achieves the
state-of-the-art TWB-Score among robot simulators built for policy
interaction (67.63, versus 65.54 for BWM and 65.39 for WoVR+), and leads them
by 9.00 points in temporal consistency and 4.25 points in trajectory accuracy
(Table~\ref{tab:triworld_main}). Policies trained with \method also improve
over their references in every setting we test: mean success rises from
71.5\% to 98.0\% on RoboTwin (Table~\ref{tab:policy_main}) and from 88.1\% to
96.8\% on LIBERO (Table~\ref{tab:libero_policy}). On three physical-robot tasks,
we post-train the policy on \method rollout samples which is more efficient. It matches the Human DAgger baseline in
mean success (48\%) and achieves higher mean task progress (85\% vs.\ 73\%,
Table~\ref{tab:real_robot_policy}).

Our contributions are threefold:
\begin{itemize}
  \item We present \urae, an action encoding that represents dual-arm motion
  as per-token camera geometry for synchronized head and wrist views and
  conditions a pretrained video transformer without lengthening the video
  sequence.
  \item We combine \urae with a hybrid linear-attention backbone and
  four-step distillation, which reduces the denoising cost of repeated
  closed-loop queries.
  \item We evaluate the model on video quality and on policy learning in
  simulation and on a physical robot.
\end{itemize}

\section{Related Work}
\label{sec:related}

\paragraph{Interactive and embodied world models}
General interactive video models such as
Cosmos-Predict2.5~\cite{nvidia2025cosmospredict25} and
LingBot-World~\cite{gao2026lingbotworld} use large video priors to predict
futures under text, camera, or navigation controls. Embodied models add robot
actions and state: ABot-PhysWorld~\cite{chen2026abotphysworld},
Ctrl-World~\cite{guo2025ctrlworld}, DreamDojo~\cite{gao2026dreamdojo},
BWM~\cite{bwm2026}, Interactive World Simulator~\cite{wang2026interactive},
and CausalWM~\cite{xu2026causalwm} explore spatial action features, latent
actions, temporal state, consistency models, or causal variables. These works
establish the value of action-conditioned prediction. Our focus is the
complementary problem of a fast, explicit geometry interface for synchronized
head and wrist views.

\paragraph{Policy learning in world models}
World models such as DayDreamer~\cite{wu2023daydreamer},
WMPO~\cite{zhu2026wmpo}, WoVR~\cite{jiang2026wovr}, and
World-Gymnast~\cite{sharma2026worldgymnast} support policy learning through
latent imagination or generated pixel rollouts.
WoVR+~\cite{zhou2026wovrplus} further improves long-horizon optimization with
proprioceptive updates, stage resets, and local rewards. These methods mainly
improve the learning protocol around a simulator. \method instead improves
the visual simulator itself. We test its rollouts through policy success in
an external simulator and on a physical robot, rather than treating imagined
reward as the final evidence.

\paragraph{Geometric control of generated video}
CameraCtrl II~\cite{he2025cameractrl2} conditions video diffusion on dense
Pl\"ucker rays; UCPE~\cite{zhang2026ucpe} uses relative ray geometry and
absolute orientation; and SANA-WM~\cite{zhu2026sanawm} combines UCPE on
latent tokens with Pl\"ucker features from every video frame.
SolarWM~\cite{huang2026solarwm} instead transforms attention features with
camera poses and intrinsics. These methods control one moving camera. \urae
extends geometric control to robot actions and synchronized head and
dual-wrist observations, both per latent slice and per video frame.

\paragraph{Efficient generation and evaluation}
Softmax attention scales quadratically with the token count.
SANA~\cite{xie2024sana} uses linear attention for efficient image synthesis,
while SANA-WM~\cite{zhu2026sanawm} mixes linear-time recurrent blocks with
occasional softmax blocks for long video. \method adopts the same hybrid
principle for robot simulation and reports measured end-to-end latency. For
evaluation, TriWorldBench~\cite{liu2026triworldbench} measures synchronized
head and wrist video quality, whereas WorldArena~\cite{worldarena2026} and
WorldArena 2.0~\cite{li2026worldarena2} test whether generated experience
improves policies. We report both visual quality and policy success outside
the learned simulator.

\section{\method}
\label{sec:method}

\begin{figure*}[t]
\centering
\includegraphics[width=\textwidth]{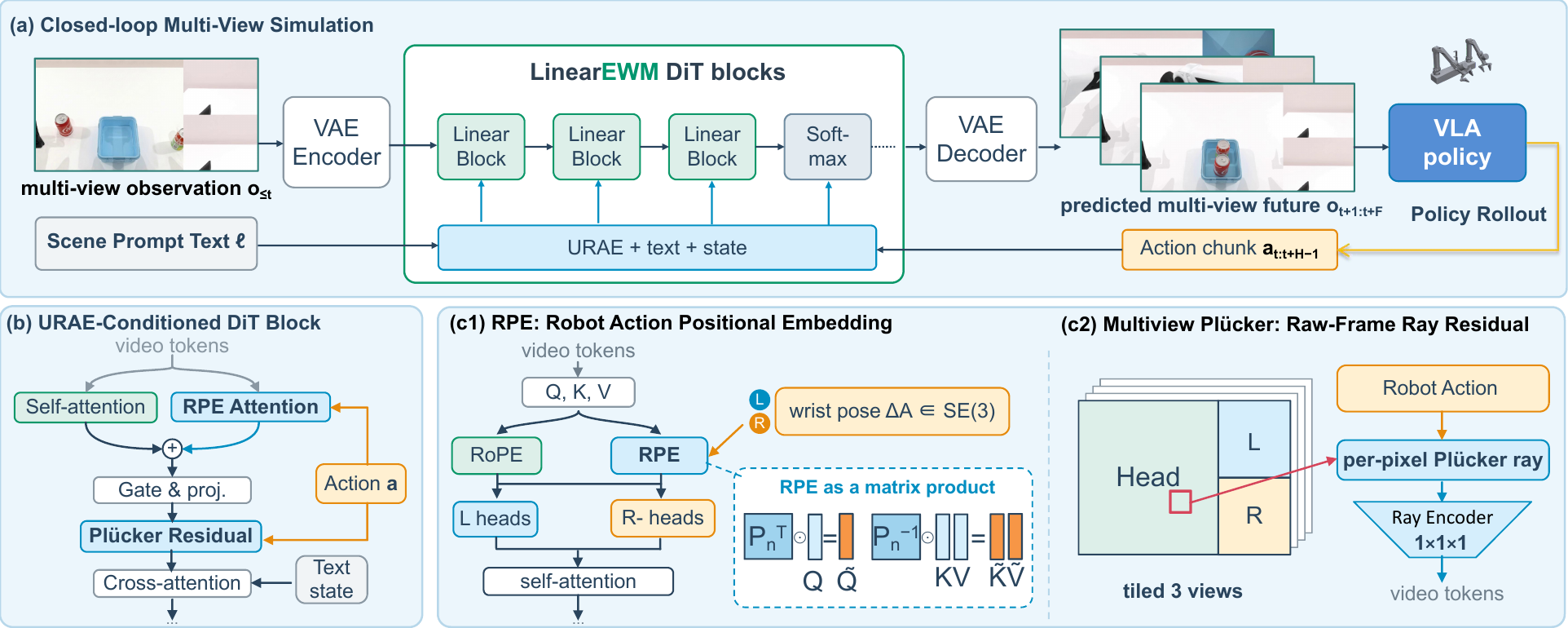}
\caption{\textbf{LinearEWM architecture.}
(a) The denoiser repeats three gated linear-attention blocks and one softmax
block. In closed loop, the policy proposes an action chunk and LinearEWM
generates the next synchronized views. (b) In each DiT block, RPE runs beside
self-attention, followed by the Multiview Pl\"ucker and gripper residual and
the text/state cross-attention. (c) URAE encodes the action geometry once per
latent slice with RPE (c1) and for every video frame with Multiview
Pl\"ucker (c2).}
\label{fig:acwm_architecture}
\end{figure*}

\method predicts future tri-view robot video from past observations and a
dual-arm action sequence (Fig.~\ref{fig:acwm_architecture}). We first define
the prediction task and its training windows (Sec.~\ref{sec:formulation}).
Because the video VAE compresses several video frames into each latent slice,
we condition the pretrained backbone with \urae, which encodes the action
geometry both per latent slice and per video frame
(Sec.~\ref{sec:conditioning}). Sec.~\ref{sec:objective} gives the training
objective, and Sec.~\ref{sec:impl} gives the backbone details.

\subsection{Problem Formulation}
\label{sec:formulation}

\paragraph{Observations and actions}
At control step $t$, the observation $o_t$ consists of the RGB images from
the head, left-wrist, and right-wrist cameras, the robot end-effector state
$s_t\in\R^{14}$ in the EE14 format defined below, and the text (an
instruction or scene description). Before video encoding, the three views are tiled into a single
picture-in-picture (PIP) canvas: the left- and right-wrist views are resized
to half the width and height of the head view and placed to its right, at
the top and bottom, respectively. The action is absolute end-effector control of
both arms, provided as a separate conditioning stream:
\begin{equation}
a_t=[\,a_t^l,\,a_t^r\,]\in\R^{14},
\end{equation}
where $a_t^v\in\R^7$ holds the position, axis--angle orientation, and gripper
command of arm $v\in\{l,r\}$. We call this 14-dimensional format EE14. Policies with other action formats are converted to EE14 at the
simulator boundary; for example, a 20-dimensional policy action that uses
6D rotations~\cite{zhou2019rotation} is converted to axis--angle and mapped to
the simulator frame.

\paragraph{Transition}
Given the episode anchor $o_0$ (the first observation), the $K$ most recent
observations, and the next $H$ actions, the world model predicts the $H$
future frames that these actions produce,
\begin{equation}
\hat y_{t+1:t+H}=\mathcal{M}(o_0,o_{t-K+1:t},a_{t:t+H-1}),
\label{eq:sim}
\end{equation}
where $\hat y$ is a future PIP video that is
split back into synchronized head and wrist observations. The model does not
predict the robot state, so in closed-loop rollout we use the last commanded
action $a_{t+H-1}$ as the robot state $s_{t+H}$ for the next query.

\paragraph{Training windows}
\label{sec:data}
Training items are cut from episodes whose RGB frames, actions, robot state,
view identifiers, timestamps, and text are aligned to one frame index. Each
item is organized around the latest observed frame $o_t$ as
\begin{equation}
\mathcal{W}_t=[o_0,\;o_{t-K+1:t},\;o_{t+1:t+H}].
\label{eq:window}
\end{equation}
The prefix holds the anchor $o_0$ and the $K$ history frames, and the
remaining $H$ frames are prediction targets. Each entry pairs a PIP frame
with the action, robot state, view, and text records at the same frame index.
Missing history is left-padded with $o_0$, and future frames past the episode
end repeat the final valid observation. A causal video VAE encodes
$\mathcal{W}_t$ into a sequence of latent slices on a spatial latent grid.
We index the slices by $\tau=0,1,2,\dots$ and let $\mathcal S_\tau$ be the
frame positions in slice $\tau$, counted within the packed window from
position $0$ at the anchor. Slice $0$ encodes the anchor, slice $1$ the
history, and slices $\tau\geq2$ the future frames.

\subsection{Unified Robot Action Encoding}
\label{sec:conditioning}

\paragraph{Overview}
\label{sec:camctrl}
\urae has two geometry paths, per-slice \rape and per-frame \mvplucker, and
two auxiliary signals, the gripper command and the robot state. Each enters the DiT block at a
different point (Fig.~\ref{fig:acwm_architecture}b). \rape runs as an
attention branch in parallel with self-attention, and the two outputs are
summed before the backbone's output gate and projection. The \mvplucker and
gripper features are then added as residuals, before cross-attention to the
text and robot state. These inputs do not depend on the backbone, and
Wan2.2-TI2V~\cite{wan2025wan22} uses the same \urae
(Sec.~\ref{sec:experiments}). We describe the implementation on Sana Video
2.0~\cite{chen2026sana} below.

\paragraph{Per-slice RPE (robot action positional embedding)}
Let $j_\tau=\max\mathcal S_\tau$. For arm $v\in\{l,r\}$, write $a_\tau^v$
for its action at packed position $j_\tau$, and let
\begin{equation}
\Delta A_\tau^v=
\mathcal{T}(a_0^v)^{-1}\mathcal{T}(a_\tau^v)\in\mathrm{SE}(3)
\label{eq:rape_cond}
\end{equation}
be its pose relative to the arm's anchor frame $E_0^v$, where
$\mathcal{T}$ converts the position and orientation of an action into a
rigid transform. The gripper command goes to the gripper branch.
We use the end-effector pose as the wrist-camera pose and unproject a
ray through each PIP token $n$. The ray
origin $\mathbf c$, its unit direction $\mathbf d$, and the camera's
$y$ axis define a local frame with $\mathbf d$ as its third axis.
$P_{\tau,n}^v\in\R^{4\times4}$ maps $E_0^v$ coordinates to this ray
frame. Each head group uses its arm's transform for all video tokens,
while \mvplucker supplies the view-specific ray fields.
Following UCPE~\cite{zhang2026ucpe}, RPE splits each head's $d_h$ channels
into $d_g=d_h/2$ geometric channels and the remaining RoPE channels.
With $P_n=P^v_{\tau,n}$, let $G_n=I_{d_g/4}\otimes P_n$ repeat the ray
transform over four-channel groups. Let $\mathcal R_n$ be the orthogonal
RoPE rotation on the remaining channels and
$\mathcal D_n=G_n\oplus\mathcal R_n^{-1}$. RPE transforms the projected
query, key, and value at each token as follows.
\begin{equation}
\begin{aligned}
\tilde{\mathbf q}_n&=\mathcal D_n^\top\mathbf q_n,\\
\tilde{\mathbf k}_n&=\mathcal D_n^{-1}\mathbf k_n,\qquad
\tilde{\mathbf v}_n=\mathcal D_n^{-1}\mathbf v_n,\\
\mathbf h_n&=\mathcal D_n\,
\operatorname{Attn}\big(\tilde{\mathbf Q},\tilde{\mathbf K},\tilde{\mathbf V}\big)_n,
\end{aligned}
\label{eq:rape_attn}
\end{equation}
where $\tilde{\mathbf Q}$, $\tilde{\mathbf K}$, and $\tilde{\mathbf V}$ stack
$\tilde{\mathbf q}_n$, $\tilde{\mathbf k}_n$, and $\tilde{\mathbf v}_n$ over
all tokens. The branch uses scaled dot-product attention over the full
sequence. The operator $\oplus$ forms a block-diagonal matrix. Each
geometric group contributes to the score through the relative transform
$P_nP_{n'}^{-1}$, where $n'$ indexes the key token. The output transform
maps the aggregated geometric values to the query's ray frame.

The RPE branch has its own QKV projections at half the token width $D$.
Both head groups run in a single attention call. At fixed width, the
per-token ray transforms add linear work in the number of video tokens.

\paragraph{Per-frame \mvplucker geometry}
RPE sees one pose per latent slice. To recover the motion inside a slice, we
use dense ray fields computed for every video frame. For a ray with origin
$\mathbf c$ and unit direction $\mathbf d$, the Pl\"ucker coordinates are
\begin{equation}
\boldsymbol\rho(\mathbf c,\mathbf d)=[\mathbf d,\;\mathbf c\times\mathbf d]\in\R^6.
\label{eq:plucker}
\end{equation}
Each view uses its own anchor reference. Head poses are relative to
the initial head camera, and wrist poses are relative to the
corresponding end-effector anchor $E_0^v$. For each frame $j$, we
align the three ray fields to their PIP tiles on the latent grid,
giving the six-channel map $\boldsymbol\rho_j$. Let $b$ be the VAE
temporal stride and $\mathcal J_\tau$ the list of $b$ frame indices
used for the ray encoder. For $\tau>0$, we use the frames of
$\mathcal S_\tau$ in chronological order. For $\tau=0$, the list starts
with the anchor and continues with the earliest history frames. Short
lists repeat the final frame. We concatenate the maps along channels,
\begin{equation}
\boldsymbol\Phi_\tau=\operatorname{Concat}_{j\in\mathcal J_\tau}
\boldsymbol\rho_j.
\label{eq:mvplucker}
\end{equation}
A shared Xavier-initialized $1{\times}1{\times}1$ ray encoder maps
$\boldsymbol\Phi_\tau$ to the token width $D$. Each DiT block adds
the result through its own projection.

\paragraph{Gripper and robot state}
For each latent slice, the gripper command of each arm at the last frame of the
slice, as in \rape, is concatenated with a left/right one-hot code and passed
through a shared MLP, so the MLP can respond differently to the two grippers.
The two features are summed, broadcast over the tokens of that slice, and added to the video tokens through a per-block projection. The current robot state $s_t$ is encoded as one additional
cross-attention context token next to the text tokens.

\subsection{Training Objective}
\label{sec:objective}

We train the world model with flow matching~\cite{lipman2023flowmatching}.
For each future slice $\tau\geq2$, we draw a flow time $\sigma_\tau\in[0,1]$
and noise $\epsilon_\tau\sim\mathcal N(0,I)$. Given clean latent $z_\tau$,
the denoiser input and velocity target are
\begin{equation}
z_\tau^{\mathrm{in}}=(1-\sigma_\tau)z_\tau+\sigma_\tau\epsilon_\tau,
\quad \dot z_\tau^\star=\epsilon_\tau-z_\tau.
\end{equation}
The prefix uses $\sigma_0=\sigma_1=0$, with $z_0^{\mathrm{in}}=z_0$ and
$z_1^{\mathrm{in}}=z_1+\eta$ for $\eta\sim\mathcal N(0,0.05^2 I)$.
Let $z^{\mathrm{in}}$ and $\boldsymbol\sigma$ stack the slice inputs and
times. The per-example loss averages over future latent entries.
\begin{equation}
\mathcal L=\operatorname{MSE}\!\left(
[f_\theta(z^{\mathrm{in}},\boldsymbol\sigma,C)]_{\tau\geq2},
[\dot z^\star]_{\tau\geq2}\right),
\label{eq:sup}
\end{equation}
Here $f_\theta$ is the denoiser and $C$ collects the text, robot state,
\rape, \mvplucker, and gripper conditions.

\paragraph{Action-control parameters}
For $L$ blocks of token width $D$ with all three control branches (\rape,
\mvplucker, and gripper) enabled,
let $r$ be the ratio of token width to RPE width ($r=2$ in our model). The
RPE QKV and output projections cost $4D^2/r$ per block, and the per-block
\mvplucker and gripper projections cost $D^2$ each, so the dominant
parameter cost is
\begin{equation}
N_{\rm ctrl} \approx LD^2\left(2+\frac{4}{r}\right).
\label{eq:action_control_params}
\end{equation}
At fixed $r$, the cost grows linearly with depth and quadratically with width.
Only the RPE term scales inversely with $r$. The shared encoders add a
one-time cost.

\begin{figure}[h]
\centering
\includegraphics[width=0.96\columnwidth,trim=360 27.6 2.4 36,clip]{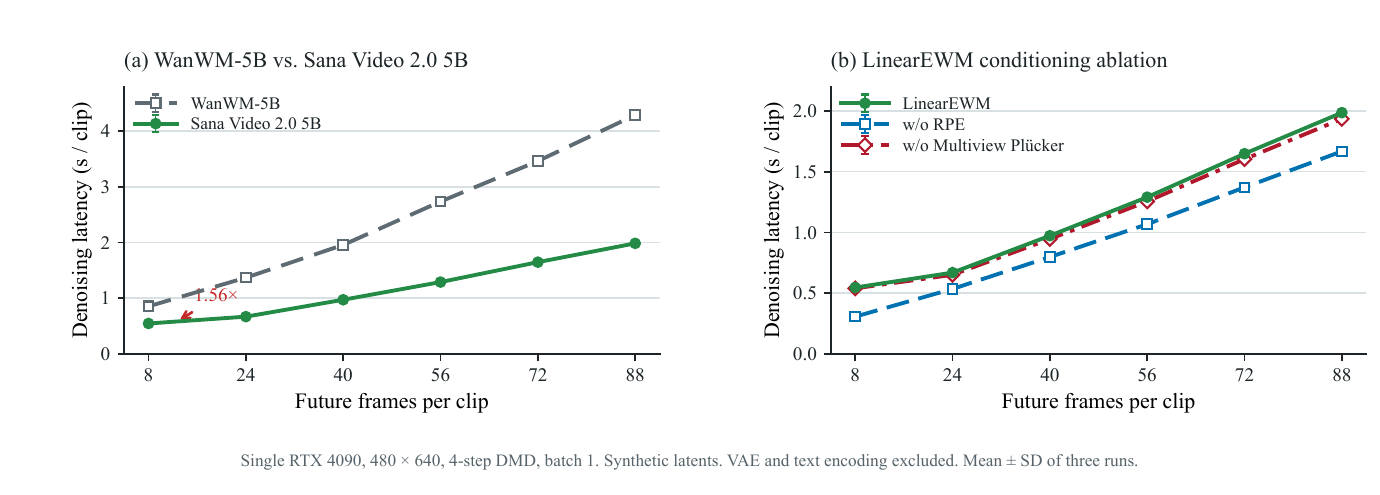}
\caption{\textbf{Inference-time scaling on one RTX 4090.}
Denoising latency versus the number of future frames for the full model and
for the model without \rape or without \mvplucker, measured at
480p with four-step DMD.}
\label{fig:inference_scaling}
\end{figure}

\section{Experiments}
\label{sec:experiments}
\captionsetup[table]{font=small,labelfont=bf,skip=5pt}

We compare the generation quality of action-conditioned world models on
RoboTwin and LIBERO. We then use \method as a robot simulator and evaluate
whether its generated experience improves policies in RoboTwin, LIBERO, and
the real world.

\subsection{Setup}
\label{sec:protocols}

\paragraph{Implementation details}
\label{sec:impl}
Our primary model uses the hybrid linear-attention backbone of
Sana Video 2.0~\cite{chen2026sana}. It keeps the first frame of the episode
as a fixed anchor and uses the eight most recent frames as context to predict
the next 40. The Wan2.2-TI2V variant~\cite{wan2025wan22} uses the same \urae
with Wan's softmax-attention backbone, native VAE, and a five-frame
conditioning prefix. We train a four-step Sana student with distribution
matching distillation (DMD)~\cite{yin2024dmd,yin2024dmd2}, matching the frozen
teacher's distribution over future video latents under the same visual and
action conditions.

\paragraph{Inference speed}
Figure~\ref{fig:inference_scaling} reports the denoising latency of the
four-step model at 480p on one RTX 4090 with batch size one as the number of
future frames grows. The two ablations measure the change in latency
from removing \rape or \mvplucker individually. The geometric
operations scale linearly with the number of video tokens at fixed
width. The RPE branch also runs scaled dot-product attention with
quadratic token-pair cost (Appendix~\ref{sec:sup_urae_complexity}).

\paragraph{Evaluation protocol}
Ablations use the
official 100-episode validation set of TriWorldBench~\cite{liu2026triworldbench}
(val100), and public results use its 500-episode test set. Policy success is
always measured outside \method, in RoboTwin 2.0~\cite{chen2025robotwin2},
LIBERO~\cite{liu2023libero}, or on hardware.

\begin{table}[h]
\centering
\caption{\textbf{RoboTwin downstream policy success (\%).}
Each synthetic method generates 25 trajectories per task, and $\pi_{0.5}$ is
evaluated on 100 clean RoboTwin trials per task. Reference results are from
BWM~\cite{bwm2026}.}
\label{tab:policy_main}
\footnotesize
\setlength{\tabcolsep}{3pt}
\begin{tabular*}{\columnwidth}{@{\extracolsep{\fill}}lccc@{}}
\toprule
Policy training source & Adjust bottle & Click bell & Avg. \\
\midrule
$\pi_{0.5}$ zero-shot~\cite{pi05} & 2.00 & 5.00 & 3.50 \\
Real demonstrations & 77.00 & 66.00 & 71.50 \\
\cmidrule(lr){1-4}
Genie Envisioner~\cite{liao2026genieenvisioner} & 7.00 & 21.00 & 14.00 \\
TesserAct~\cite{zhen2025tesseract} & 1.00 & 35.00 & 18.00 \\
RoboMaster~\cite{fu2026robomaster} & 7.00 & 68.00 & 37.50 \\
Vidar~\cite{feng2025vidar} & 13.00 & 53.00 & 33.00 \\
WoW synthetic~\cite{chi2025wow} & 45.00 & 71.00 & 58.00 \\
Wan2.2 synthetic~\cite{wan2025wan22} & 15.00 & 41.00 & 28.00 \\
BWM synthetic~\cite{bwm2026} & 98.00 & 91.00 & 94.50 \\
\method & \textbf{99.00} & \textbf{97.00} & \textbf{98.00} \\
\bottomrule
\end{tabular*}
\end{table}

\begin{table*}[t]
\centering
\caption{\textbf{TriWorldBench generation and validation ablations.}
The top block lists public scores on the 500-episode test set from the
official leaderboard~\cite{triworldleaderboard}; the bottom block lists our
runs on the official 100-episode validation set. Except for the Wan-based
variant, all validation variants use Sana Video 2.0. TWB-Score aggregates
19 metrics. All scores range from 0 to 100, and higher is better.}
\label{tab:triworld_main}
\resizebox{\textwidth}{!}{
\renewcommand{\arraystretch}{1.04}
\begin{tabular}{lcccccccc}
\toprule
Model & TWB-Score & \shortstack{Tri-View\\Consistency} &
\shortstack{Task\\Alignment} & \shortstack{Physical and\\3D Coherence} &
\shortstack{Motion\\Quality} & \shortstack{Temporal\\Consistency} &
\shortstack{Visual\\Quality} & \shortstack{Trajectory\\Accuracy} \\
\midrule
Ctrl-World~\cite{guo2025ctrlworld} & 38.98 & 57.42 & 43.72 & 34.67 & 29.28 & 46.17 & 16.64 & 6.09 \\
DreamDojo~\cite{gao2026dreamdojo} & 51.72 & 69.63 & 56.24 & 43.84 & 27.96 & 60.84 & 21.02 & 16.61 \\
Fysiverse-Video~\cite{triworldleaderboard} & 63.62 & 79.65 & 80.04 & 58.02 & 40.13 & 64.88 & 29.90 & 37.40 \\
XiaomiAutoWM~\cite{zhou2026xiaomiautowm} & 63.94 & 81.28 & 80.68 & 53.97 & 42.29 & 64.06 & 29.07 & 42.85 \\
WoVR+~\cite{zhou2026wovrplus} & 65.39 & \textbf{82.37} & 82.80 & 57.13 & 43.68 & 64.10 & 31.14 & 45.27 \\
BWM~\cite{bwm2026} & 65.54 & 81.87 & \textbf{86.05} & 60.40 & 41.29 & 62.81 & 31.42 & 41.97 \\
CausalWM~\cite{xu2026causalwm} & 66.04 & 81.99 & 84.70 & \textbf{61.21} & 42.33 & 63.46 & \textbf{34.50} & 42.98 \\
\midrule
LinearEWM (Sana, official test) & \textbf{67.63} & 81.84 & 83.49 & 59.34 & \textbf{46.01} & \textbf{73.10} & 33.75 & \textbf{49.52} \\
\midrule
\multicolumn{9}{l}{\textit{Official validation set (100 episodes; separate from the public test leaderboard)}} \\
\multicolumn{9}{l}{\textit{All variants below are Sana-based except LinearEWM (Wan-based).}} \\
\midrule
LinearEWM w/o anchor scene & 60.21 & 77.88 & 75.20 & 50.43 & 38.10 & 62.59 & 24.12 & 32.68 \\
LinearEWM w/o text & 63.56 & 81.46 & 79.89 & 54.59 & 41.71 & 62.46 & 28.77 & 41.95 \\
LinearEWM w/o RPE & 58.80 & 75.12 & 72.65 & 48.96 & 37.63 & \textbf{63.33} & 23.90 & 31.46 \\
LinearEWM w/o Multiview Pl\"ucker & 62.83 & 79.92 & 78.47 & 50.93 & 44.67 & 62.71 & 27.44 & 46.57 \\
LinearEWM (Wan-based) & \textbf{65.00} & 80.77 & 82.15 & \textbf{57.97} & \textbf{44.68} & 62.94 & \textbf{32.54} & \textbf{48.98} \\
LinearEWM & \textbf{65.00} & \textbf{81.98} & \textbf{82.17} & 57.72 & 43.48 & 62.35 & 31.85 & 47.42 \\
\bottomrule
\end{tabular}}
\end{table*}

\subsection{RoboTwin and TriWorldBench}

\paragraph{TriWorldBench generation quality}
TriWorldBench is built on RoboTwin episodes. Given the initial head and
wrist observations and a reference dual-arm action sequence, each model
generates the future head and wrist videos, which are scored on seven
dimensions; the TWB-Score aggregates their 19 metrics
(Table~\ref{tab:triworld_main}). On the official test split, \method obtains
67.63 TWB-Score, the highest among the listed systems. It is 2.09 and 2.24
points above BWM and WoVR+, the two world models also used for policy
learning, and 1.59 points above CausalWM. The gains come mainly from the
dimensions that depend on action control: temporal consistency
($+8.22$ points over the next-best result), trajectory accuracy ($+4.25$),
and motion quality ($+2.33$). Temporal consistency measures whether the
video stays coherent across frames, and trajectory accuracy measures how
closely the predicted end-effector motion follows the commanded trajectory.
These are the properties that \rape and \mvplucker target, because both
encode the commanded poses as explicit camera geometry. \method is close to
the best result on tri-view consistency (within 0.53 points) and visual
quality, and trails BWM on task alignment and CausalWM on physical and 3D
coherence.

\paragraph{Conditioning ablations}
On the official validation set, the full Sana and Wan variants both reach
65.00 TWB-Score. The same \urae design thus conditions 5B-class video
backbones with hybrid linear attention (Sana) and with softmax attention
(Wan). Their profiles differ slightly: Sana scores higher on tri-view
consistency, and Wan on trajectory accuracy.
The Sana ablations separate the contribution of each condition.
Removing \rape causes the largest drop, 6.20 points on TWB-Score and 15.96
points on trajectory accuracy, and also lowers tri-view consistency and
physical and 3D coherence. Without the per-slice wrist-camera geometry, the
model loses track of where each arm moves. Removing the anchor scene costs
4.79 TWB points and 14.74 trajectory points, because the model can no longer
recover the scene layout once the robot moves away from its initial view.
Removing \mvplucker costs 2.17 TWB points but only 0.85 trajectory points;
its main effect is on tri-view consistency and physical and 3D coherence,
which matches its role of adding per-frame geometry for all three views
within each slice. Removing the scene-layout text has the smallest effect
(1.44 TWB points), mostly through lower visual quality.

\paragraph{Downstream policy success}
Following the WorldArena data-engine protocol~\cite{bwm2026,worldarena2026},
we use 25 trajectories per task from each world model to fine-tune a separate
head-view $\pi_{0.5}$ policy~\cite{pi05} for 10,000 updates. We evaluate each
policy on 100 clean RoboTwin trials per task (Table~\ref{tab:policy_main}).
Training on \method rollouts yields 98.0\% mean success, 26.5 percentage points
above the real-demonstration baseline and 3.5 points above BWM. The largest
gain over BWM is on Click bell (97\% vs.\ 91\%).

\begin{figure}[h]
\centering
\includegraphics[width=\columnwidth]{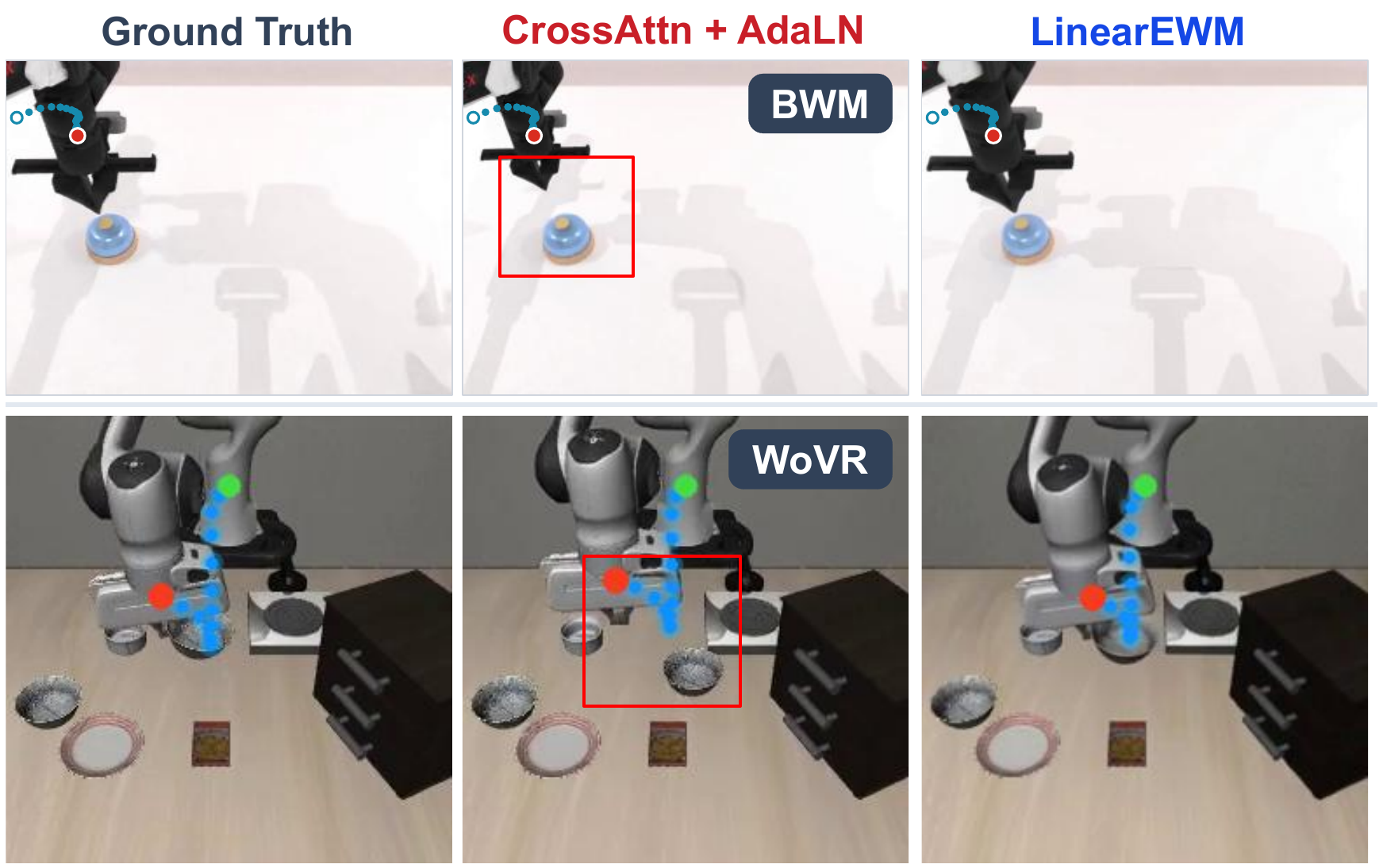}
\caption{\textbf{LinearEWM action conditioning.}
BWM (top)~\cite{bwm2026} and WoVR (bottom)~\cite{jiang2026wovr} feed action
embeddings to cross-attention and modulate denoising features through
timestep-conditioned normalization (AdaLN); red boxes mark their failures.
Given the same initial observations and actions, \method more closely matches
the reference gripper pose and object placement in these examples.}
\label{fig:libero_linearewm_wovr}
\end{figure}

\subsection{LIBERO}

\begin{table*}[t]
\centering
\caption{\textbf{LIBERO rollout fidelity and throughput.}
Each fidelity triplet reports results for 128, 256, and 512 generated
frames, in that order. WoVR and \method both generate at $256\times256$.
FPS counts newly generated frames per second. Baseline values come from
Table~1 of WoVR~\cite{jiang2026wovr}.}
\label{tab:libero_fidelity}
{\footnotesize
\setlength{\tabcolsep}{3pt}
\renewcommand{\arraystretch}{1.14}
\begin{tabular*}{\textwidth}{@{\extracolsep{\fill}}lccccc@{}}
\toprule
Method & FPS $\uparrow$ & LPIPS $\downarrow$ & FID $\downarrow$ &
FVD $\downarrow$ & FloLPIPS $\downarrow$ \\
\midrule
EVAC~\cite{jiang2025enerverseac} & 1.35 & 0.106\,/\,0.130\,/\,0.146 & 44.337\,/\,49.153\,/\,46.528 & 423.132\,/\,354.983\,/\,345.818 & 0.166\,/\,0.192\,/\,0.205 \\
Cosmos-Predict2~\cite{nvidia2025cosmospredict2} & 3.50 & 0.164\,/\,0.226\,/\,0.315 & 77.555\,/\,106.324\,/\,165.862 & 304.456\,/\,203.853\,/\,275.737 & 0.281\,/\,0.306\,/\,0.265 \\
OpenSora (WMPO)~\cite{zheng2024opensora,zhu2026wmpo} & 7.00 & 0.069\,/\,0.082\,/\,0.105 & 33.413\,/\,33.577\,/\,38.478 & 111.643\,/\,94.998\,/\,89.391 & 0.113\,/\,0.122\,/\,0.156 \\
WoVR~\cite{jiang2026wovr} & 23.0 & 0.047\,/\,0.063\,/\,0.091 & 18.553\,/\,24.378\,/\,34.252 & 39.047\,/\,50.041\,/\,68.011 & \textbf{0.079}\,/\,0.102\,/\,0.154 \\
\method & \textbf{72.7} & \textbf{0.035\,/\,0.045\,/\,0.063} & \textbf{7.085\,/\,7.794\,/\,9.777} & \textbf{23.525\,/\,23.990\,/\,26.281} & 0.081\,/\,\textbf{0.093\,/\,0.116} \\
\bottomrule
\end{tabular*}}
\end{table*}

\paragraph{Long-horizon video quality}
Table~\ref{tab:libero_fidelity} compares video fidelity over 128-, 256-, and
512-frame rollouts. \method achieves the lowest LPIPS~\cite{zhang2018lpips},
FID~\cite{heusel2017fid}, and FVD~\cite{unterthiner2018fvd} at every horizon,
and its quality degrades far more slowly as the rollout grows: from 128 to
512 frames, its FVD rises by 12\%, compared with 74\% for WoVR. The
motion-sensitive FloLPIPS~\cite{danier2022flolpips} favors WoVR only at 128
frames, by a small margin, and favors \method at longer horizons. \method
therefore stays faithful over the long rollouts that policy RL requires. It
also reaches 72.7 FPS at $256\times256$, $3.16\times$ WoVR's throughput at
the same resolution and $10.4\times$ the reported throughput of OpenSora.

\paragraph{Policy success after simulator RL}
Starting from full-trajectory SFT of OpenVLA-OFT, RL in \method raises
mean success in LIBERO from 88.1\% to 96.8\% (Table~\ref{tab:libero_policy}),
with gains on all four suites and the largest on Object and Long. The
post-trained policy reaches the highest mean among the listed methods and
matches or exceeds WoVR on three of the four suites. Because success is
measured in LIBERO itself, these gains show that rollouts generated by
\method are useful for policy learning.

\begin{table}[h]
\centering
\caption{\textbf{LIBERO policy optimization.} Success rate (\%) in LIBERO
on the four ten-task suites, starting from full-trajectory SFT. Avg. is the
unweighted mean over suites. Baseline scores are from Table~2 of
WoVR~\cite{jiang2026wovr} and use their own training data and rollout
settings.}
\label{tab:libero_policy}
\resizebox{\columnwidth}{!}{
\begin{tabular}{llccccc}
\toprule
SFT regime & Method & Spatial & Object & Goal & Long & Avg. \\
\midrule
Full trajectory & OpenVLA-OFT SFT~\cite{kim2025openvlaoft} & 93.6 & 83.0 & 90.0 & 85.6 & 88.1 \\
 & Online GRPO~\cite{shao2024deepseekmath} & 94.6 & 86.2 & 92.2 & 85.8 & 89.7 \\
 & WMPO~\cite{zhu2026wmpo} & 95.0 & 94.8 & 92.8 & 87.0 & 92.4 \\
 & WoVR~\cite{jiang2026wovr} & \textbf{98.8} & \textbf{98.8} & 94.8 & 91.4 & 96.0 \\
 & \method simulator RL & \textbf{98.8} & 98.4 & \textbf{96.2} & \textbf{93.8} & \textbf{96.8} \\
\bottomrule
\end{tabular}}
\end{table}

\paragraph{Qualitative comparison}
Figure~\ref{fig:libero_linearewm_wovr} compares two selected frames from
rollouts with matched initial observations and actions. BWM and WoVR inject
actions through cross-attention and AdaLN, and the red boxes mark where they
fail: the gripper misses the commanded pose. Given the same actions, \method keeps the gripper pose and object
placement close to the reference, which shows more precise action following
during manipulation.

\begin{table*}[t]
\centering
\caption{\textbf{Physical-robot task progress and success.}
Phone, Box, and Printer denote Pack phone, Pack box, and Refill printer.
Means are over the three tasks shown. Bold marks the best value.}
\label{tab:real_robot_policy}
\begin{tabular*}{\textwidth}{@{\extracolsep{\fill}}l*{8}{c}@{}}%
\toprule
\multirow{2}{*}{Condition} &
\multicolumn{4}{c}{Task progress} & \multicolumn{4}{c}{Task success} \\
\cmidrule(lr){2-5}\cmidrule(lr){6-9}
 & Phone & Box & Printer & Mean
 & Phone & Box & Printer & Mean \\
\midrule
SFT Init & 0.32 & 0.69 & 0.24 & 0.42
         & 0.00 & 0.15 & 0.00 & 0.05 \\
Human DAgger & 0.62 & \textbf{0.91} & 0.66 & 0.73
       & 0.30 & \textbf{0.70} & 0.45 & \textbf{0.48} \\
LinearEWM DAgger & 0.82 & 0.80 & 0.74 & 0.79 & \textbf{0.35} & 0.60 & 0.35 & 0.43 \\
LinearEWM DAgger+ & \textbf{0.88} & 0.87 & \textbf{0.80} & \textbf{0.85}  & \textbf{0.35} & 0.60 & \textbf{0.50} & \textbf{0.48} \\
\bottomrule
\end{tabular*}
\end{table*}

\begin{figure*}[t]
\centering
\includegraphics[width=\textwidth]{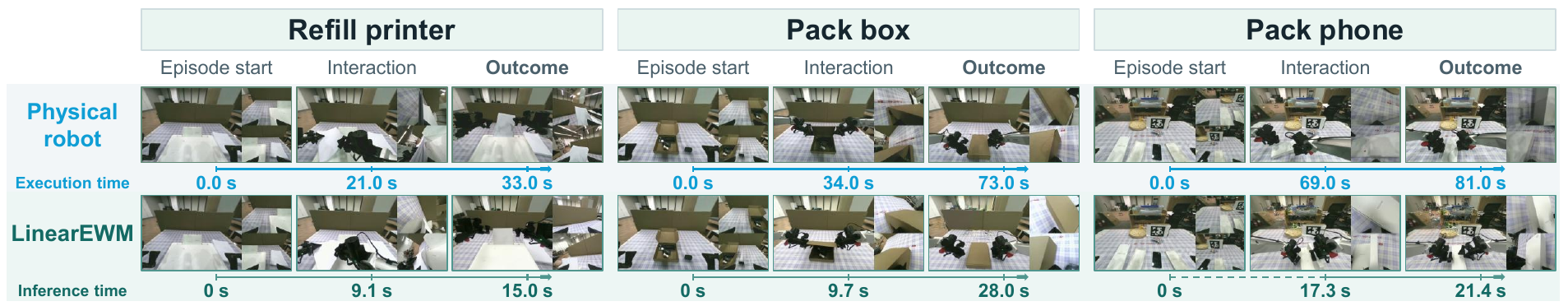}
\caption{\textbf{Paired physical and simulated rollouts.}
Each task shows the start, interaction, and outcome of a successful physical
recording (top) and a successful \method rollout from the same episode
(bottom). Times in the physical row come from robot timestamps or the 30\,Hz
capture. Inference time in the bottom row is the estimated cumulative
LinearEWM sampler time for four-step denoising.}
\label{fig:real_robot_qualitative}
\end{figure*}

\subsection{Physical-Robot Evaluation}

\paragraph{Setup and post-training pipeline}
We use \method as an interactive simulator in a real-world VLA post-training
pipeline on three contact-rich bimanual tasks: Pack phone, Pack box, and
Refill printer. The base $\pi_{0.5}$ policy (SFT Init) is trained on about
125 hours of demonstrations, roughly 40 hours per task. Starting from
real observations, \method generates trajectories driven by $\pi_{0.5}$
or recorded robot commands. We retain trajectories after review and use
them for policy post-training.

Human DAgger~\cite{ross2011dagger,kelly2019hgdagger} uses 4.5 hours of
demonstrations and human takeover data on the robot. LinearEWM DAgger uses
4.5 hours of reviewed simulator rollouts. LinearEWM DAgger+ expands the
rollout pool by editing backgrounds, objects, and lighting in the initial
images and retaining another 6 hours of screened rollouts.
Appendix~\ref{sec:sup_vlm_human} gives the screening and mixing details.

\paragraph{Policy post-training objective}
SFT Init reports the demonstration-trained $\pi_{0.5}$ baseline.
We fine-tune the actor with offline flow-matching behavior cloning.
The target for each observation is its aligned action chunk. For simulated
episodes, these targets are the logged commands that drove the rollout.
The actor minimizes the mean per-sample flow-matching loss
$\ell_i(\theta)$ over the sampled batch $\mathcal{B}$,
\begin{equation}
\mathcal{L}_{\mathrm{actor}}(\theta)
 = \frac{1}{|\mathcal{B}|}\sum_{i\in\mathcal{B}}\ell_i(\theta).
\label{eq:real_actor_loss}
\end{equation}

\paragraph{Post-training rules}
\textbf{Human DAgger} follows HG-DAgger~\cite{ross2011dagger,kelly2019hgdagger}.
Its DAgger pool contains human demonstrations and takeover segments on
the physical robot. \textbf{LinearEWM DAgger} uses rollouts retained after
human review. \textbf{LinearEWM DAgger+} adds the VLM-screened rollouts to
that pool. Each variant samples action chunks in equal proportions from
the original SFT demonstrations and its DAgger pool.

\paragraph{Physical-robot policy success}
Table~\ref{tab:real_robot_policy} reports task progress and terminal success.
Mean success rises from 5\% for SFT Init to 43\% with LinearEWM DAgger and
48\% with LinearEWM DAgger+. With the same 4.5 hours of data,
LinearEWM DAgger reaches higher mean task progress than Human DAgger
(79\% vs.\ 73\%) and slightly lower mean success (43\% vs.\ 48\%), without
any human intervention on the robot. Adding 6 hours of generated rollouts
raises success to 48\%, matching Human DAgger, and task progress to 85\%;
the gain in success comes from Refill printer (35\% to 50\%). LinearEWM
DAgger+ is higher on Pack phone and Refill printer and lower on Pack
box. These results cover three tasks without uncertainty estimates across
trials and seeds.

\paragraph{Progress versus success}
Task progress credits each completed stage, whereas success requires the
whole task. The \method policies reach later stages more often than Human
DAgger, but the gap shrinks for success; on Pack phone, LinearEWM DAgger+
reaches 88\% progress but 35\% success. The remaining failures often occur in
the final contact-rich steps, which \method cannot capture through contact
forces and which human operators correct directly on the robot.

\paragraph{Speed and parallelism}
Human DAgger needs a robot and an operator for every episode. \method
rollouts run faster than physical execution (\eg, 28.0\,s vs.\ 73.0\,s on Pack
box in Fig.~\ref{fig:real_robot_qualitative}) and in parallel across GPUs,
which makes the extra 6 hours in LinearEWM DAgger+ cheap to produce.

\paragraph{Paired rollout examples}
Figure~\ref{fig:real_robot_qualitative} pairs successful physical and
generated episodes. The generated rollouts reproduce each task stage, with
small differences in arm pose. It shows that \method captures flexible paper handling in
Refill printer and precise manipulation in Pack box. The long-horizon Pack
phone rollout maintains coherent task progression through completion,
illustrating the reliability of \method across these manipulation settings.


\FloatBarrier
\section{Limitations and Broader Impact}
\label{sec:limitations}

\textbf{Limitations.}
The physical-robot evaluation covers three tasks without uncertainty
estimates across trials and seeds, and generalization to other objects,
horizons, and robot platforms remains open. \method predicts RGB
observations, not contact forces or robot states, so plausible videos can
hide failed grasps or collisions, and these errors may accumulate in closed
loop. \rape and \mvplucker also require synchronized views and accurate
camera calibration.

\noindent\textbf{Broader impact.}
By reducing physical data collection and risky exploration, \method may lower
the cost and hardware burden of robot-policy development. 

\section{Conclusion}

We presented \method, an interface-level route from heterogeneous video
generators to a tri-view robot simulator. \urae combines \rape attention and
temporally packed \mvplucker fields. These encodings and robot state retain
common physical semantics while entering Sana and Wan at their native
block locations.
On TriWorldBench, \method leads the listed methods in temporal
consistency, motion quality, and trajectory accuracy. Generated experience
improves external policy success over the reference policies on RoboTwin and
LIBERO. LinearEWM DAgger+ and Human DAgger both reach 48\% mean
success on the three hardware tasks.

\clearpage
\phantomsection
\pdfbookmark[0]{References}{references}
{\fontsize{8.5pt}{10pt}\selectfont
\setlength{\bibsep}{0.5pt}
\bibliographystyle{ieeenat_fullname}
\bibliography{references}}

@article{bwm2026,
  title={Bwm: A low-cost high-fidelity world simulator for robot learning},
  author={BWM Team and others},
  journal={arXiv preprint arXiv:2607.29302},
  year={2026}
}

@article{chen2025robotwin2,
  title={Robotwin 2.0: A scalable data generator and benchmark with strong domain randomization for robust bimanual robotic manipulation},
  author={Chen, Tianxing and Chen, Zanxin and Chen, Baijun and Cai, Zijian and Liu, Yibin and Li, Zixuan and Liang, Qiwei and Lin, Xianliang and Ge, Yiheng and Gu, Zhenyu and others},
  journal={arXiv preprint arXiv:2506.18088},
  year={2025}
}

@article{chen2026abotphysworld,
  title={Abot-physworld: Interactive world foundation model for robotic manipulation with physics alignment},
  author={Chen, Yuzhi and Chen, Ronghan and Huo, Dongjie and Yang, Yandan and Qi, Dekang and Liu, Haoyun and Lin, Tong and Zeng, Shuang and Xiao, Junjin and Chang, Xinyuan and others},
  journal={arXiv preprint arXiv:2603.23376},
  year={2026}
}

@article{chen2026sana,
  title={SANA-Video 2.0: Hybrid Linear Attention with Attention Residuals for Efficient Video Generation},
  author={Chen, Junsong and Yu, Jincheng and Li, Yitong and Xue, Shuchen and Liu, Haozhe and Xin, Jingyu and Zhao, Yuyang and Ye, Tian and Wu, Zhangjie and Wang, Zian and others},
  journal={arXiv preprint arXiv:2607.21553},
  year={2026}
}

@article{chi2025wow,
  title={Wow: Towards a world omniscient world model through embodied interaction},
  author={Chi, Xiaowei and Jia, Peidong and Fan, Chun-Kai and Ju, Xiaozhu and Mi, Weishi and Zhang, Kevin and Qin, Zhiyuan and Tian, Wanxin and Ge, Kuangzhi and Li, Hao and others},
  journal={arXiv preprint arXiv:2509.22642},
  year={2025}
}

@inproceedings{danier2022flolpips,
  title={Flolpips: A bespoke video quality metric for frame interpolation},
  author={Danier, Duolikun and Zhang, Fan and Bull, David},
  booktitle={2022 Picture Coding Symposium (PCS)},
  pages={283--287},
  year={2022},
  organization={IEEE}
}

@article{feng2025vidar,
  title={Vidar: Embodied video diffusion model for generalist manipulation},
  author={Feng, Yao and Tan, Hengkai and Mao, Xinyi and Xiang, Chendong and Liu, Guodong and Huang, Shuhe and Su, Hang and Zhu, Jun},
  journal={arXiv preprint arXiv:2507.12898},
  year={2025}
}

@inproceedings{fu2026robomaster,
  title={Learning video generation for robotic manipulation with collaborative trajectory control},
  author={Fu, Xiao and Wang, Xintao and Liu, Xian and Bai, Jianhong and Xu, Runsen and Wan, Pengfei and Zhang, Di and Lin, Dahua},
  booktitle={International Conference on Learning Representations},
  volume={2026},
  pages={144128--144142},
  year={2026}
}

@article{gao2026dreamdojo,
  title={Dreamdojo: A generalist robot world model from large-scale human videos},
  author={Gao, Shenyuan and Liang, William and Zheng, Kaiyuan and Malik, Ayaan and Ye, Seonghyeon and Yu, Sihyun and Tseng, Wei-Cheng and Dong, Yuzhu and Mo, Kaichun and Lin, Chen-Hsuan and others},
  journal={arXiv preprint arXiv:2602.06949},
  year={2026}
}

@article{gao2026lingbotworld,
  title={Advancing open-source world models},
  author={Team, Robbyant and Gao, Zelin and Wang, Qiuyu and Zeng, Yanhong and Zhu, Jiapeng and Cheng, Ka Leong and Li, Yixuan and Wang, Hanlin and Xu, Yinghao and Ma, Shuailei and others},
  journal={arXiv preprint arXiv:2601.20540},
  year={2026}
}

@inproceedings{guo2025ctrlworld,
  title={Ctrl-world: A controllable generative world model for robot manipulation},
  author={Guo, Yanjiang and Shi, Lucy and Chen, Jianyu and Finn, Chelsea},
  booktitle={International Conference on Learning Representations},
  volume={2026},
  pages={6121--6138},
  year={2026}
}

@inproceedings{he2025cameractrl2,
  title={Cameractrl ii: Dynamic scene exploration via camera-controlled video diffusion models},
  author={He, Hao and Yang, Ceyuan and Lin, Shanchuan and Xu, Yinghao and Wei, Meng and Gui, Liangke and Zhao, Qi and Wetzstein, Gordon and Jiang, Lu and Li, Hongsheng},
  booktitle={2025 IEEE/CVF International Conference on Computer Vision (ICCV)},
  pages={13416--13426},
  year={2025},
  organization={IEEE}
}

@article{heusel2017fid,
  title={Gans trained by a two time-scale update rule converge to a local nash equilibrium},
  author={Heusel, Martin and Ramsauer, Hubert and Unterthiner, Thomas and Nessler, Bernhard and Hochreiter, Sepp},
  journal={Advances in neural information processing systems},
  volume={30},
  year={2017}
}

@article{huang2026solarwm,
  title={SolarWM: Open Data and Scalable Training for Long-Horizon Video World Models},
  author={Huang, Junchao and Fang, Guian and Qian, Shengju and Kong, Xianghao and Zhao, Zhuoran and Huang, Wei and Du, Yihua and Zhang, Zixin and Cui, Justin and Gu, Yuchao and others},
  journal={arXiv preprint arXiv:2609.02886},
  year={2026}
}

@article{jiang2025enerverseac,
  title={Enerverse-ac: Envisioning embodied environments with action condition},
  author={Jiang, Yuxin and Chen, Shengcong and Huang, Siyuan and Chen, Liliang and Zhou, Pengfei and Liao, Yue and He, Xindong and Liu, Chiming and Li, Hongsheng and Yao, Maoqing and others},
  journal={arXiv preprint arXiv:2505.09723},
  year={2025}
}

@article{jiang2026wovr,
  title={Wovr: World models as reliable simulators for post-training vla policies with rl},
  author={Jiang, Zhennan and Zhou, Shangqing and Jiang, Yutong and Huang, Zefang and Wei, Mingjie and Chen, Yuhui and Zhou, Tianxing and Guo, Zhen and Lin, Hao and Zhang, Quanlu and others},
  journal={arXiv preprint arXiv:2602.13977},
  year={2026}
}

@inproceedings{kelly2019hgdagger,
  title={Hg-dagger: Interactive imitation learning with human experts},
  author={Kelly, Michael and Sidrane, Chelsea and Driggs-Campbell, Katherine and Kochenderfer, Mykel J},
  booktitle={2019 International Conference on Robotics and Automation (ICRA)},
  pages={8077--8083},
  year={2019},
  organization={IEEE}
}

@article{kim2025openvlaoft,
  title={Fine-tuning vision-language-action models: Optimizing speed and success},
  author={Kim, Moo Jin and Finn, Chelsea and Liang, Percy},
  journal={arXiv preprint arXiv:2502.19645},
  year={2025}
}

@article{li2026worldarena2,
  title={WorldArena 2.0: Extending Embodied World Model Benchmarking on Modality, Functionality and Platform},
  author={Shang, Yu and Tang, Yinzhou and Ma, Yiding and Li, Zhuohang and Jin, Lei and Su, Weikang and Jin, Xin and Wang, Zhaolu and Wang, Ziyou and Zhang, Xin and others},
  journal={arXiv preprint arXiv:2605.17912},
  year={2026}
}

@inproceedings{liao2026genieenvisioner,
  title={Genie envisioner: A unified world foundation platform for robotic manipulation},
  author={Liao, Yue and Zhou, Pengfei and Huang, Siyuan and Yang, Donglin and Chen, Shengcong and Jiang, Yuxin and Hu, Yue and Liu, Si and Luo, Jianlan and Chen, Liliang and others},
  booktitle={International Conference on Learning Representations},
  volume={2026},
  pages={88446--88463},
  year={2026}
}

@article{lipman2023flowmatching,
  title={Flow matching for generative modeling},
  author={Lipman, Yaron and Chen, Ricky TQ and Ben-Hamu, Heli and Nickel, Maximilian and Le, Matt},
  journal={arXiv preprint arXiv:2210.02747},
  year={2022}
}

@article{liu2023libero,
  title={Libero: Benchmarking knowledge transfer for lifelong robot learning},
  author={Liu, Bo and Zhu, Yifeng and Gao, Chongkai and Feng, Yihao and Liu, Qiang and Zhu, Yuke and Stone, Peter},
  journal={Advances in Neural Information Processing Systems},
  volume={36},
  pages={44776--44791},
  year={2023}
}

@misc{liu2026triworldbench,
  title        = {{TriWorldBench}: A Benchmark Evaluating Triple-View Embodied World Models},
  key          = {TriWorldBench},
  year         = {2026},
  howpublished = {\url{https://github.com/TriWorldBench/TriWorldBench}},
  note         = {GitHub repository}
}

@misc{minimax2026h3,
  author={{MiniMax}},
  title={{MiniMax H3}: An open model breaking the boundaries between tasks and modalities},
  year={2026},
  note={URL \url{https://www.minimax.io/blog/minimax-h3}}
}

@misc{nvidia2025cosmospredict2,
  title={Cosmos-Predict2: World Simulation Model for Physical AI},
  author={NVIDIA},
  url={https://github.com/nvidia-cosmos/cosmos-predict2},
  year={2025}
}

@article{nvidia2025cosmospredict25,
  title={World Simulation with Video Foundation Models for Physical AI},
  author={NVIDIA and Ali, Arslan and Bai, Junjie and Bala, Maciej and Balaji, Yogesh and Blakeman, Aaron and Cai, Tiffany and Cao, Jiaxin and Cao, Tianshi and Cha, Elizabeth and Chao, Yu-Wei and Chattopadhyay, Prithvijit and Chen, Mike and Chen, Yongxin and Chen, Yu and Cheng, Shuai and Cui, Yin and Diamond, Jenna and Ding, Yifan and Fan, Jiaojiao and Fan, Linxi and Feng, Liang and Ferroni, Francesco and Fidler, Sanja and Fu, Xiao and Gao, Ruiyuan and Ge, Yunhao and Gu, Jinwei and Gupta, Aryaman and Gururani, Siddharth and El Hanafi, Imad and Hassani, Ali and Hao, Zekun and Huffman, Jacob and Jang, Joel and Jannaty, Pooya and Kautz, Jan and Lam, Grace and Li, Xuan and Li, Zhaoshuo and Liao, Maosheng and Lin, Chen-Hsuan and Lin, Tsung-Yi and Lin, Yen-Chen and Ling, Huan and Liu, Ming-Yu and Liu, Xian and Lu, Yifan and Luo, Alice and Ma, Qianli and Mao, Hanzi and Mo, Kaichun and Nah, Seungjun and Narang, Yashraj and Panaskar, Abhijeet and Pavao, Lindsey and Pham, Trung and Ramezanali, Morteza and Reda, Fitsum and Reed, Scott and Ren, Xuanchi and Shao, Haonan and Shen, Yue and Shi, Stella and Song, Shuran and Stefaniak, Bartosz and Sun, Shangkun and Tang, Shitao and Tasmeen, Sameena and Tchapmi, Lyne and Tseng, Wei-Cheng and Varghese, Jibin and Wang, Andrew Z. and Wang, Hao and Wang, Haoxiang and Wang, Heng and Wang, Ting-Chun and Wei, Fangyin and Xu, Jiashu and Yang, Dinghao and Yang, Xiaodong and Ye, Haotian and Ye, Seonghyeon and Zeng, Xiaohui and Zhang, Jing and Zhang, Qinsheng and Zheng, Kaiwen and Zhu, Andrew and Zhu, Yuke},
  journal={arXiv preprint arXiv:2511.00062},
  year={2025}
}

@article{pi05,
  title={{$\pi_{0.5}$}: A Vision-Language-Action Model with Open-World Generalization},
  author={Intelligence, Physical and Black, Kevin and Brown, Noah and Darpinian, James and Dhabalia, Karan and Driess, Danny and Esmail, Adnan and Equi, Michael and Finn, Chelsea and Fusai, Niccolo and others},
  journal={arXiv preprint arXiv:2504.16054},
  year={2025}
}

@inproceedings{ross2011dagger,
  title={A reduction of imitation learning and structured prediction to no-regret online learning},
  author={Ross, St{\'e}phane and Gordon, Geoffrey and Bagnell, Drew},
  booktitle={Proceedings of the fourteenth international conference on artificial intelligence and statistics},
  pages={627--635},
  year={2011},
  organization={JMLR Workshop and Conference Proceedings}
}

@article{shao2024deepseekmath,
  title={Deepseekmath: Pushing the limits of mathematical reasoning in open language models},
  author={Shao, Zhihong and Wang, Peiyi and Zhu, Qihao and Xu, Runxin and Song, Junxiao and Bi, Xiao and Zhang, Haowei and Zhang, Mingchuan and Li, YK and Wu, Yang and others},
  journal={arXiv preprint arXiv:2402.03300},
  year={2024}
}

@article{sharma2026worldgymnast,
  title={World-gymnast: Training robots with reinforcement learning in a world model},
  author={Sharma, Ansh Kumar and Sun, Yixiang and Lu, Ninghao and Zhang, Yunzhe and Liu, Jiarao and Yang, Sherry},
  journal={arXiv preprint arXiv:2602.02454},
  year={2026}
}

@misc{triworldleaderboard,
  title        = {{TriWorldBench} Official Leaderboard},
  author       = {{TriWorldBench Team}},
  howpublished = {\url{https://www.triworldbench.com/}},
  note         = {Accessed November 2026},
  year         = {2026}
}

@article{unterthiner2018fvd,
  title={Towards accurate generative models of video: A new metric \& challenges},
  author={Unterthiner, Thomas and Van Steenkiste, Sjoerd and Kurach, Karol and Marinier, Raphael and Michalski, Marcin and Gelly, Sylvain},
  journal={arXiv preprint arXiv:1812.01717},
  year={2018}
}

@article{wan2025wan22,
  title={Wan: Open and advanced large-scale video generative models},
  author={Wan, Team and Wang, Ang and Ai, Baole and Wen, Bin and Mao, Chaojie and Xie, Chen-Wei and Chen, Di and Yu, Feiwu and Zhao, Haiming and Yang, Jianxiao and others},
  journal={arXiv preprint arXiv:2503.20314},
  year={2025}
}

@article{wang2026interactive,
  title={Interactive world simulator for robot policy training and evaluation},
  author={Wang, Yixuan and Syed, Rhythm and Wu, Fangyu and Zhang, Mengchao and Onol, Aykut and Barreiros, Jose and Nayyeri, Hooshang and Dear, Tony and Zhang, Huan and Li, Yunzhu},
  journal={arXiv preprint arXiv:2603.08546},
  year={2026}
}

@article{worldarena2026,
  title={Worldarena: A unified benchmark for evaluating perception and functional utility of embodied world models},
  author={Shang, Yu and Li, Zhuohang and Ma, Yiding and Su, Weikang and Jin, Xin and Wang, Ziyou and Jin, Lei and Zhang, Xin and Tang, Yinzhou and Su, Haisheng and others},
  journal={AI Open},
  volume={7},
  pages={208--226},
  year={2026},
  publisher={Elsevier}
}

@inproceedings{wu2023daydreamer,
  title={Daydreamer: World models for physical robot learning},
  author={Wu, Philipp and Escontrela, Alejandro and Hafner, Danijar and Abbeel, Pieter and Goldberg, Ken},
  booktitle={Conference on robot learning},
  pages={2226--2240},
  year={2023},
  organization={PMLR}
}

@article{xie2024sana,
  title={Sana: Efficient high-resolution image synthesis with linear diffusion transformers},
  author={Xie, Enze and Chen, Junsong and Chen, Junyu and Cai, Han and Tang, Haotian and Lin, Yujun and Zhang, Zhekai and Li, Muyang and Zhu, Ligeng and Lu, Yao and others},
  journal={arXiv preprint arXiv:2410.10629},
  year={2024}
}

@misc{xu2026causalwm,
  title={CausalWM: Causal Chain-of-Thought Reasoning for Embodied World Model},
  author={Ziming Xu and Shuang Liang and Ruobing Han and Ziqiao Xi and Mingxing Rao and Kun Zhou and Zijun Zhang and Yuchen Yan and Yufan Wei and Junbo Huang and Yifei Shao and Fang Nan and Biwei Huang},
  year={2026},
  eprint={2609.23184},
  archivePrefix={arXiv},
  primaryClass={cs.CV},
  url={https://arxiv.org/abs/2609.23184},
}

@inproceedings{yin2024dmd,
  title={One-step diffusion with distribution matching distillation},
  author={Yin, Tianwei and Gharbi, Micha{\"e}l and Zhang, Richard and Shechtman, Eli and Durand, Fredo and Freeman, William T and Park, Taesung},
  booktitle={2024 IEEE/CVF Conference on Computer Vision and Pattern Recognition (CVPR)},
  pages={6613--6623},
  year={2024},
  organization={IEEE}
}

@article{yin2024dmd2,
  title={Improved distribution matching distillation for fast image synthesis},
  author={Yin, Tianwei and Gharbi, Micha{\"e}l and Park, Taesung and Zhang, Richard and Shechtman, Eli and Durand, Fredo and Freeman, William T},
  journal={Advances in neural information processing systems},
  volume={37},
  pages={47455--47487},
  year={2024}
}

@inproceedings{zhang2018lpips,
  title={The unreasonable effectiveness of deep features as a perceptual metric},
  author={Zhang, Richard and Isola, Phillip and Efros, Alexei A and Shechtman, Eli and Wang, Oliver},
  booktitle={2018 IEEE/CVF conference on computer vision and pattern recognition},
  pages={586--595},
  year={2018},
  organization={IEEE}
}

@inproceedings{zhang2026ucpe,
  title={Unified camera positional encoding for controlled video generation},
  author={Zhang, Cheng and Li, Boying and Wei, Meng and Cao, Yan-Pei and Gambardella, Camilo and Phung, Dinh and Cai, Jianfei},
  booktitle={Proceedings of the IEEE/CVF Conference on Computer Vision and Pattern Recognition},
  pages={38027--38037},
  year={2026}
}

@article{zhen2025tesseract,
  title={Tesseract: learning 4d embodied world models},
  author={Zhen, Haoyu and Sun, Qiao and Zhang, Hongxin and Li, Junyan and Zhou, Siyuan and Du, Yilun and Gan, Chuang},
  journal={arXiv preprint arXiv:2504.20995},
  year={2025}
}

@article{zheng2024opensora,
  title={Open-sora: Democratizing efficient video production for all},
  author={Zheng, Zangwei and Peng, Xiangyu and Yang, Tianji and Shen, Chenhui and Li, Shenggui and Liu, Hongxin and Zhou, Yukun and Li, Tianyi and You, Yang},
  journal={arXiv preprint arXiv:2412.20404},
  year={2024}
}

@inproceedings{zhou2019rotation,
  title={On the continuity of rotation representations in neural networks},
  author={Zhou, Yi and Barnes, Connelly and Lu, Jingwan and Yang, Jimei and Li, Hao},
  booktitle={2019 IEEE/CVF Conference on Computer Vision and Pattern Recognition (CVPR)},
  pages={5738--5746},
  year={2019},
  organization={IEEE}
}

@article{zhou2026wovrplus,
  title={WoVR+: World Model as Reliable Simulator for Versatile VLA Policy Optimization with RL},
  author={Zhou, Shangqing and Jiang, Zhennan and Ma, Ning and Fu, Xin and Zheng, Yupeng and Tian, Shuai and Li, Huangrui and Liu, Jiahao and Yu, Chao and Xia, Zhongpu and others},
  journal={arXiv preprint arXiv:2610.17922},
  year={2026}
}

@article{zhou2026xiaomiautowm,
  title={Xiaomi Auto World Model: A Joint World Model Integrating Reconstruction and Generation for Autonomous Driving},
  author={Zhou, Lijun and Luo, Hongcheng and Zhu, Zhenxin and Chi, Cheng and Tu, Mingfei and Xiong, Kaixin and Gong, Lei and Wu, Zhanqian and Zhang, Zehan and Li, Fangzhen and others},
  journal={arXiv preprint arXiv:2605.18137},
  year={2026}
}

@article{zhu2026sanawm,
  title={Sana-wm: Efficient minute-scale world modeling with hybrid linear diffusion transformer},
  author={Zhu, Haoyi and Liu, Haozhe and Zhao, Yuyang and Ye, Tian and Chen, Junsong and Yu, Jincheng and He, Tong and Han, Song and Xie, Enze},
  journal={arXiv preprint arXiv:2605.15178},
  year={2026}
}

@inproceedings{zhu2026wmpo,
  title={Wmpo: World model-based policy optimization for vision-language-action models},
  author={Zhu, Fangqi and Yan, Zhengyang and Hong, Zicong and Shou, Quanxin and Ma, Xiao and Guo, Song},
  booktitle={International Conference on Learning Representations},
  volume={2026},
  pages={62486--62502},
  year={2026}
}

\clearpage
\appendix
\setcounter{figure}{0}
\setcounter{table}{0}
\setcounter{equation}{0}
\renewcommand{\thefigure}{S\arabic{figure}}
\renewcommand{\thetable}{S\arabic{table}}
\renewcommand{\theequation}{S\arabic{equation}}
\renewcommand{\theHfigure}{appendix.\arabic{figure}}
\renewcommand{\theHtable}{appendix.\arabic{table}}
\renewcommand{\theHequation}{appendix.\arabic{equation}}
\twocolumn[{%
  \pdfbookmark[0]{Appendix}{appendix}%
  \centering\Large\bfseries Appendix\par\vspace{0.9em}%
}]

\raggedbottom
\setcounter{topnumber}{2}
\setlength{\textfloatsep}{14pt plus 2pt minus 2pt}
\setlength{\dbltextfloatsep}{10pt plus 2pt minus 2pt}

\section{Inference Speed and Generation Quality}
\label{sec:sup_model_speed}

\subsection{Throughput and Video Quality}
\label{sec:sup_same_resolution_speed}

\captionsetup{hypcap=false}
\setlength{\stripsep}{12pt}
\begin{strip}
\centering
{\footnotesize
\setlength{\tabcolsep}{2pt}
\renewcommand{\arraystretch}{1.05}
\begin{tabular*}{\textwidth}{@{\extracolsep{\fill}}lcrrrrrrrrr@{}}
\toprule
Model / backbone & Resolution & FPS $\uparrow$ & TWB &
\makecell{Tri-view\\consist.} & \makecell{Task\\align.} &
\makecell{Physical /\\3D coher.} & \makecell{Motion\\quality} &
\makecell{Temporal\\consist.} & \makecell{Visual\\quality} &
\makecell{Trajectory\\accuracy} \\
\midrule
\makecell[l]{MiniMax H3 33B\\\emph{Single-stream DiT}} &
$480\times960$ & 0.3 & 63.40 & 79.63 & 79.27 & 53.43 & 44.04 & \textbf{63.31} & 30.07 & \textbf{52.54} \\
\addlinespace[1pt]
\makecell[l]{Wan2.2-TI2V-5B\\\emph{Dense softmax DiT}} &
$480\times960$ & 1.5 & 62.82 & 80.35 & 78.75 & 52.32 & 42.90 & 62.75 & 26.79 & 45.36 \\
\addlinespace[1pt]
\makecell[l]{Wan2.2-TI2V-5B\\\emph{Dense softmax DiT}} &
$736\times1280$ & 0.7 & \textbf{65.00} & 80.77 & 82.15 & \textbf{57.97} & \textbf{44.68} & 62.94 & \textbf{32.54} & 48.98 \\
\addlinespace[1pt]
\makecell[l]{Sana Video 2.0 5B\\\emph{Hybrid linear/softmax DiT}} &
$736\times1280$ & 2.4 & \textbf{65.00} & \textbf{81.98} & \textbf{82.17} & 57.72 & 43.48 & 62.35 & 31.85 & 47.42 \\
\addlinespace[1pt]
\makecell[l]{Sana DMD (4 steps)\\\emph{Hybrid linear/softmax DiT}} &
$736\times1280$ & \textbf{18.3} & 63.63 & 80.87 & 78.44 & 55.90 & 41.85 & 63.19 & 30.75 & 46.01 \\
\bottomrule
\end{tabular*}}
\captionsetup{position=bottom,justification=raggedright,singlelinecheck=false}
\captionof{table}{\textbf{Backbone throughput and TriWorldBench scores.}
TriWorldBench~\cite{liu2026triworldbench} results use 100 validation episodes.
TWB averages 19 scores on a 0--100 scale. FPS counts newly generated
frames per second under each reported setting. Bold marks the best value
for each metric.}
\label{tab:sup_resolution_speed}
\end{strip}

\paragraph{TriWorldBench quality and throughput}
At $736\times1280$, the 30-step Sana and Wan variants both score 65.00
TWB, with the throughput of 2.4 and 0.7 FPS, respectively
(Table~\ref{tab:sup_resolution_speed}). Four-step Sana DMD reaches
18.3 FPS, $7.6\times$ the throughput of the 30-step Sana
variant, with a 1.37-point drop in TWB.

\subsection{Backbone Architectures}
\label{sec:sup_backbone_architectures}

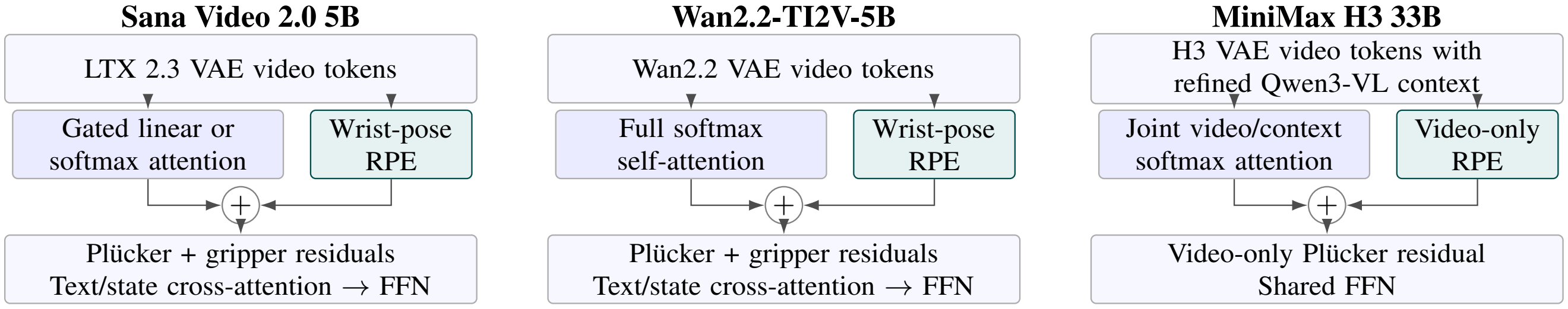
\begin{figure*}[!t]
\centering
\resizebox{\textwidth}{!}{\begin{tikzpicture}[
  y=0.80cm,
  font=\footnotesize,
  heading/.style={font=\small\bfseries},
  box/.style={rounded corners=1.5pt, draw=black!32, align=center,
    minimum height=0.70cm, inner xsep=3pt, inner ysep=2pt},
  stream/.style={box, text width=4.62cm, fill=blue!3},
  attention/.style={box, text width=2.56cm, fill=blue!8},
  control/.style={box, text width=1.44cm, fill=teal!10, draw=teal!60!black},
  merge/.style={circle, draw=black!50, minimum size=3.8mm, inner sep=0pt},
  flow/.style={-{Latex[length=1.6mm, width=1.1mm]}, draw=black!70}
]
  \foreach \column/\model/\tokens/\attentionText/\rpeText/\post in {
    0/{Sana Video 2.0 5B}/{LTX 2.3 VAE video tokens}/
      {Gated linear or\\softmax attention}/{Wrist-pose\\RPE}/
      {Pl\"ucker + gripper residuals\\Text/state cross-attention $\to$ FFN},
    5.56/{Wan2.2-TI2V-5B}/{Wan2.2 VAE video tokens}/
      {Full softmax\\self-attention}/{Wrist-pose\\RPE}/
      {Pl\"ucker + gripper residuals\\Text/state cross-attention $\to$ FFN},
    11.12/{MiniMax H3 33B}/{H3 VAE video tokens with\\refined Qwen3-VL context}/
      {Joint video/context\\softmax attention}/{Video-only\\RPE}/
      {Video-only Pl\"ucker residual\\Shared FFN}
  }{
    \begin{scope}[shift={(\column,0)}]
      \node[heading] at (0,0) {\model};
      \node[stream] (tokens) at (0,-0.67) {\tokens};
      \node[attention] (main) at (-0.95,-1.64) {\attentionText};
      \node[control] (rpe) at (1.54,-1.64) {\rpeText};
      \node[merge] (sum) at (0,-2.42) {$+$};
      \node[stream] (post) at (0,-3.24) {\post};
      \draw[flow] (tokens.south -| main.north) -- (main.north);
      \draw[flow] (tokens.south -| rpe.north) -- (rpe.north);
      \draw[flow] (main.south) |- (sum.west);
      \draw[flow] (rpe.south) |- (sum.east);
      \draw[flow] (sum.south) -- (post.north);
    \end{scope}
  }
\end{tikzpicture}}
\captionsetup{skip=5pt,justification=raggedright,singlelinecheck=false}
\caption{\textbf{Denoiser blocks for Sana, Wan, and MiniMax H3.}
RPE runs in parallel with self-attention.}
\label{fig:sup_backbone_blocks}
\vspace{6pt}
\end{figure*}

We adapt Sana Video 2.0 5B~\cite{chen2026sana},
Wan2.2-TI2V-5B~\cite{wan2025wan22}, and MiniMax H3 33B~\cite{minimax2026h3}.
Each variant encodes the head and two wrist views as one picture-in-picture
video. The robot action positional embedding (RPE) encodes wrist poses in
parallel with self-attention, and a residual adds multiview Pl\"ucker
features after attention. VAE strides
are ordered as time, height, and width. Figure~\ref{fig:sup_backbone_blocks}
shows how the branches enter each backbone.

\paragraph{Scene-layout text}
When provided during training or inference, the text describes the objects
in the scene and their spatial arrangement. For the text-conditioned Sana
setting, we drop this description with probability $0.5$ during training
so it can be omitted at inference.

\paragraph{Training Details}
The reference AdamW recipe for joint fine-tuning uses a global batch size
of 512 for Sana, Wan, and H3. It uses two parameter groups with learning
rates of $10^{-5}$ for the backbone and $10^{-4}$ for the action-control
modules.

\paragraph{Sana Video 2.0 5B}
The 32-block DiT has width 2,560. It repeats three gated linear-attention
blocks followed by one softmax block and uses Block Attention Residuals
across groups of 8 blocks. The LTX 2.3 VAE uses a stride of
$8\times32\times32$, and the DiT attends to Gemma-2 text
embeddings. The robot-state token joins that context.
Pl\"ucker and gripper residuals enter before cross-attention.

\paragraph{Wan2.2-TI2V-5B}
The dense DiT has 30 blocks of width 3,072, with full softmax
self-attention and UMT5-XXL text cross-attention. The Wan2.2 VAE uses a
stride of $4\times16\times16$, followed by $1\times2\times2$ latent
patches. The ray-based branch shares the backbone's
attention output projection, and the Pl\"ucker and gripper residuals feed
the video tokens before cross-attention. 

\paragraph{MiniMax H3 33B}
The video-only variant uses a 24-channel H3 video VAE and a 50-block DiT of
width 5,376. A two-block refiner processes the Qwen3-VL conditioning
features, which are prepended to the video tokens for joint softmax
attention. Wrist-pose attention and the Pl\"ucker
residual update the video tokens. Gripper and state features are added to
the video input embeddings. The evaluated variant uses
rank-384 LoRA on attention and feed-forward projections.

\paragraph{Action-control parameters}
In Eq.~\eqref{eq:action_control_params}, $L$ counts DiT blocks, $D$ is the token
width, and $r$ is the ratio of token width to RPE width. All three backbones
use $r=2$. Sana, Wan, and H3 use $(L,D)=(32,2560)$, $(30,3072)$, and
$(50,5376)$, respectively. Their action-control modules contain
approximately 0.85B, 1.16B, and 2.97B parameters.

\begin{figure*}[!t]
\centering
\includegraphics[width=\textwidth]{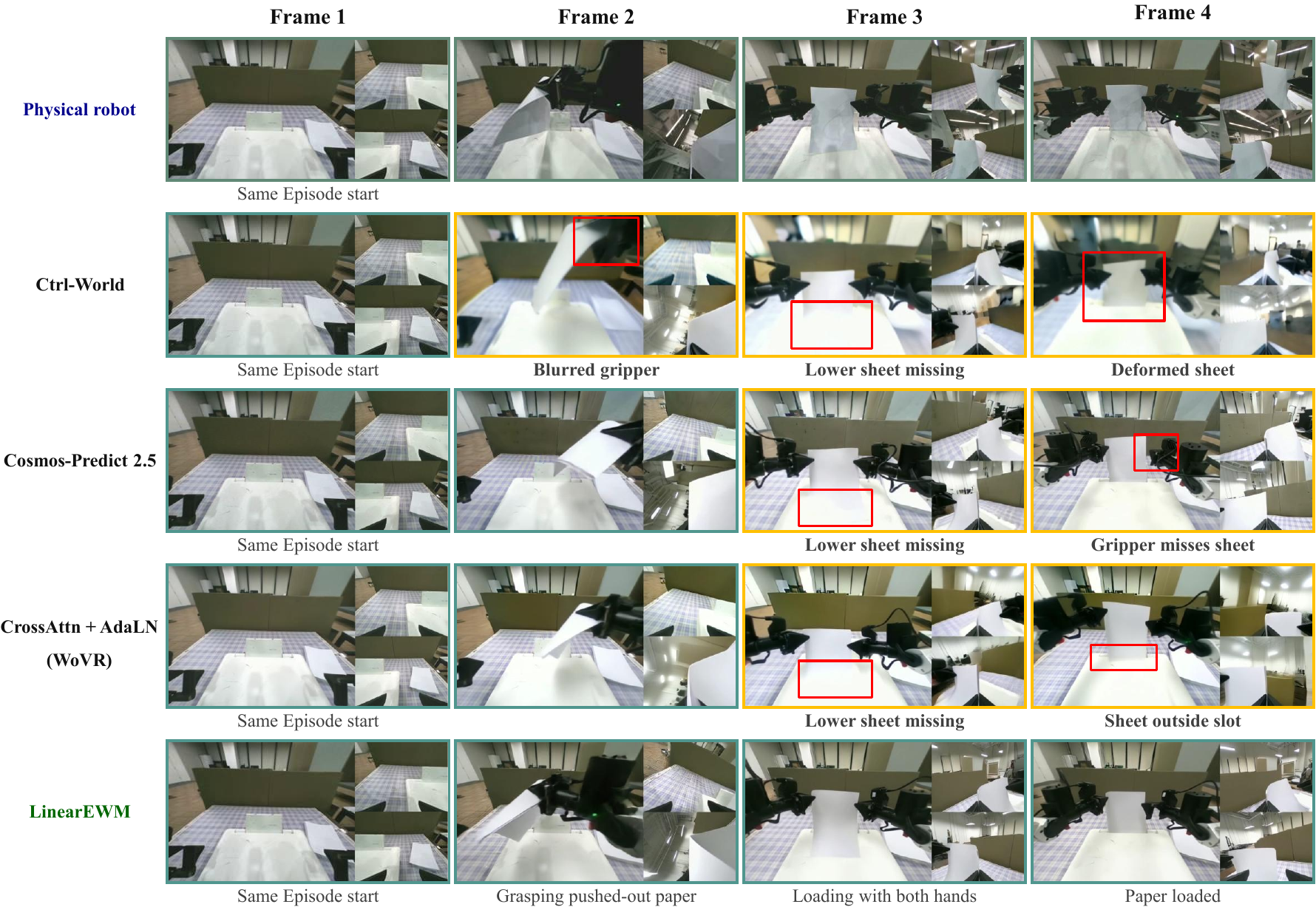}
\caption{\textbf{Refill printer rollout comparison.}
Selected video frames from rollouts of the SFT $\pi_{0.5}$ policy on the
physical robot and in Ctrl-World~\cite{guo2025ctrlworld},
Cosmos-Predict~2.5~\cite{nvidia2025cosmospredict25},
WoVR~\cite{jiang2026wovr}, and \method.
All rollouts start from the same observation frame.
Yellow borders and red boxes mark visible errors.}
\label{fig:sup_refill_printer_case11}
\vspace{5pt}
\end{figure*}

\section{Physical-Robot Evaluation and Rollouts}
\label{sec:sup_real_robot}
\label{sec:sup_paired_success}

\begin{table}[tb]
\vspace*{3pt}
\centering
\small
\setlength{\tabcolsep}{4pt}
\begin{tabularx}{\columnwidth}{@{}ll>{\raggedright\arraybackslash}X@{}}
\toprule
Task & Stage & Milestone \\
\midrule
\multirow[t]{6}{*}{Pack phone} & I & Grasp the phone \\
 & II & Place and adjust the phone \\
 & III & Grasp the instruction leaflet \\
 & IV & Insert and adjust the leaflet \\
 & V & Grasp the lid \\
 & VI & Fit and adjust the lid \\
\midrule
\multirow[t]{3}{*}{Pack box} & I & Pick and place the objects \\
 & II & Lift and fold down the lid \\
 & III & Close the lid \\
\midrule
\multirow[t]{5}{*}{Refill printer} & I & Push the paper forward \\
 & II & Grasp the pushed-out paper \\
 & III & Transport the grasped paper \\
 & IV & Transfer it to the left hand \\
 & V & Load the printer using both hands \\
\bottomrule
\end{tabularx}
\captionsetup{position=bottom,justification=raggedright,singlelinecheck=false}
\caption{\textbf{Physical-robot progress milestones.}}
\label{tab:sup_progress_rubric}
\end{table}

\subsection{Tasks and Policy Post-Training}

We use approximately 40 hours of demonstrations per task for policy SFT.
Human DAgger uses 4.5 hours of demonstrations and takeovers. LinearEWM
DAgger retains 4.5 hours of rollouts. Generating this video at 30\,Hz takes
approximately 3.4 H20 GPU-hours. LinearEWM DAgger+ adds 6 hours of
VLM-screened rollouts (Sec.~\ref{sec:sup_vlm_human}).

Simulator rollouts start from photographs of the task scene. DAgger+ edits
the backgrounds, objects, and lighting before rollout. Each generated
observation is paired with the logged action chunk that produced the next
observation.

\paragraph{Training examples and sampling}
Each example pairs the head and wrist views, task prompt, and state with a
chunk of 30 actions. The policy starts from the measured robot state and
uses the previous chunk's final action as the state input for the
subsequent query. We sample SFT and DAgger chunks in a $1{:}1$ ratio at an
actor learning rate of $10^{-5}$.

\subsection{Task-Progress Evaluation}
\label{sec:sup_task_progress}

An episode receives equal credit for each completed milestone
(Table~\ref{tab:sup_progress_rubric}). For $k$ completed milestones out
of $M$, progress is
\begin{equation}
\mathrm{Progress}=\frac{k}{M},\qquad 0\leq k\leq M.
\label{eq:sup_task_progress}
\end{equation}
Binary success requires completing the full task. We average each metric
over physical trials within each task.
Normalizing by $M$ puts tasks with different numbers of milestones on the
same scale.

\enlargethispage{4pt}
\subsection{VLM Screening}
\label{sec:sup_vlm_human}

We use Qwen3.5-397B-A17B in our VLM-based rollout screening pipeline and
compare its decisions with human judgments on 300 validation replays. Among the rollouts the VLM screen marks
as successful, 93.94\% are also marked successful by human reviewers.
The screen selects DAgger+ training rollouts. Final policy performance is
measured on separate physical trials scored with the task rubric.

\subsection{Paired Policy Evaluation}
\label{sec:sup_policy_evaluator}

We compare the same $\pi_{0.5}$ checkpoints on matched episodes in both
settings (Table~\ref{tab:sup_policy_evaluator}).
Policies~1 and~2 share the task-specific SFT initialization
and use a global batch size of 2,048. We evaluate both at step 6,000.
Policy~1 uses human-approved rollouts. Policy~2 adds VLM-screened
rollouts (Sec.~\ref{sec:sup_vlm_human}). Across the six task--policy settings, physical and simulated
success rates have a Pearson correlation of $r=0.979$.
The largest difference is 10 percentage points. Both post-trained policies exceed the SFT baseline on both tasks
in physical and simulated rollouts.

\begin{table}[t]
\vspace*{3pt}
\centering
\footnotesize
\setlength{\tabcolsep}{2.5pt}
\begin{tabularx}{\columnwidth}{@{}*{4}{>{\centering\arraybackslash}X}@{}}
\toprule
Task & Policy & Physical (\%) & LinearEWM (\%) \\
\midrule
\multirow{3}{*}{\textit{Pack box}} & SFT & 10.0 (2/20) & 10.0 (2/20) \\
& Policy 1 & 60.0 (12/20) & 55.0 (11/20) \\
& Policy 2 & 60.0 (12/20) & 50.0 (10/20) \\
\midrule
\multirow{3}{*}{\textit{Pack phone}} & SFT & 10.0 (2/20) & 10.0 (2/20) \\
& Policy 1 & 35.0 (7/20) & 35.0 (7/20) \\
& Policy 2 & 35.0 (7/20) & 40.0 (8/20) \\
\bottomrule
\end{tabularx}
\captionsetup{position=bottom,font=footnotesize,justification=raggedright,singlelinecheck=false}
\caption{\textbf{Human-judged success on paired rollout videos.}
Reviewers judge task completion from physical-robot recordings
(Physical) and rollout videos generated by \method. Parentheses give
the number judged successful out of the number reviewed.}
\label{tab:sup_policy_evaluator}
\end{table}

\subsection{Selected Rollout Comparisons}

\paragraph{Refill printer case study}
In Figure~\ref{fig:sup_refill_printer_case11}, all rollouts start from the
same observation. Ctrl-World~\cite{guo2025ctrlworld} blurs the gripper in
Frame~2. In Frame~3, Ctrl-World, Cosmos-Predict~2.5 and WoVR lose part of the sheet. In Frame~4, Ctrl-World still deforms the
sheet, Cosmos-Predict~2.5 misses it, and WoVR leaves it outside the slot.
\method preserves the sheet during loading and seats it in the slot, with gripper placement close to the physical recording.

\begin{figure*}[p]
  \centering
  \includegraphics[width=\textwidth,height=.93\textheight,keepaspectratio]{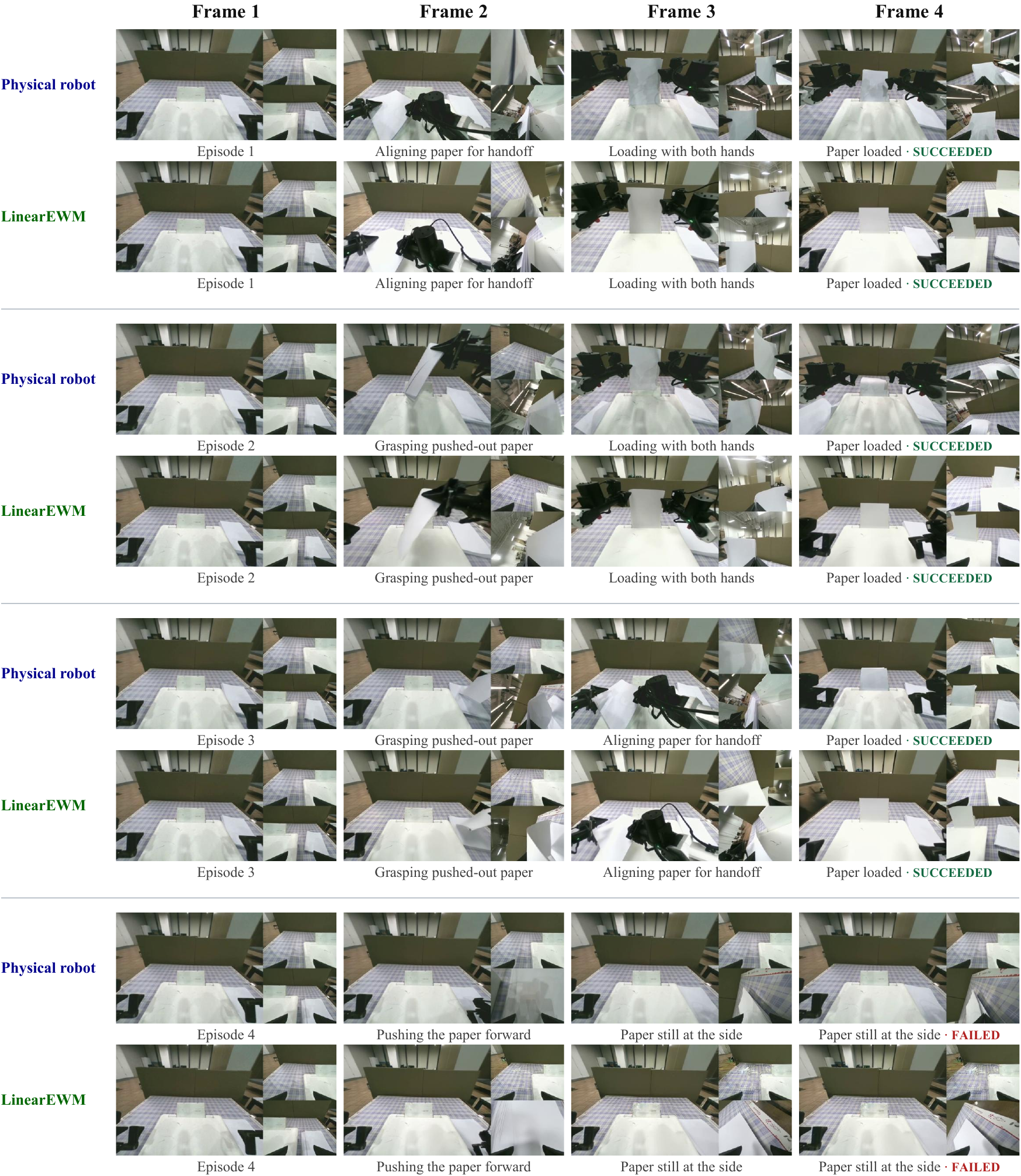}
  \captionsetup{skip=3pt,singlelinecheck=false}
  \caption{\textbf{Refill printer.} Selected frames from paired physical-robot and
   \method rollouts with a shared start frame. Both rollouts are judged
   successful in the top three pairs and failed in the bottom pair.}
  \label{fig:sup_selected_refill_printer}
\end{figure*}

\begin{figure*}[p]
  \centering
  \includegraphics[width=\textwidth,height=.93\textheight,keepaspectratio]{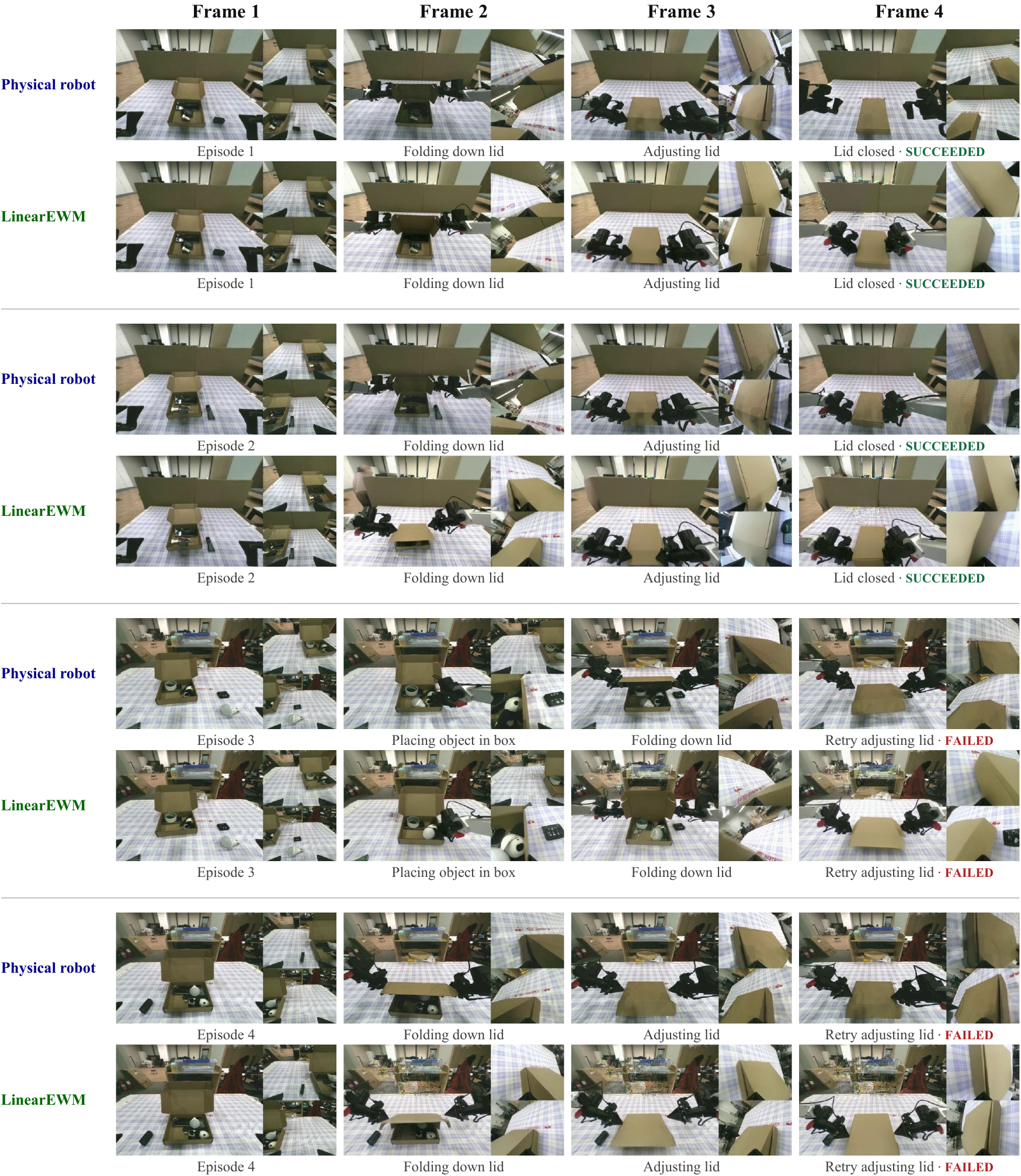}
  \captionsetup{skip=3pt,singlelinecheck=false}
  \caption{\textbf{Pack box.} Selected frames from paired physical-robot and \method
   rollouts with a shared start frame. Both rollouts are judged successful
   in the top two pairs and failed in the bottom two pairs.}
  \label{fig:sup_selected_pack_box}
\end{figure*}

\begin{figure*}[p]
  \centering
  \includegraphics[width=\textwidth,height=.93\textheight,keepaspectratio]{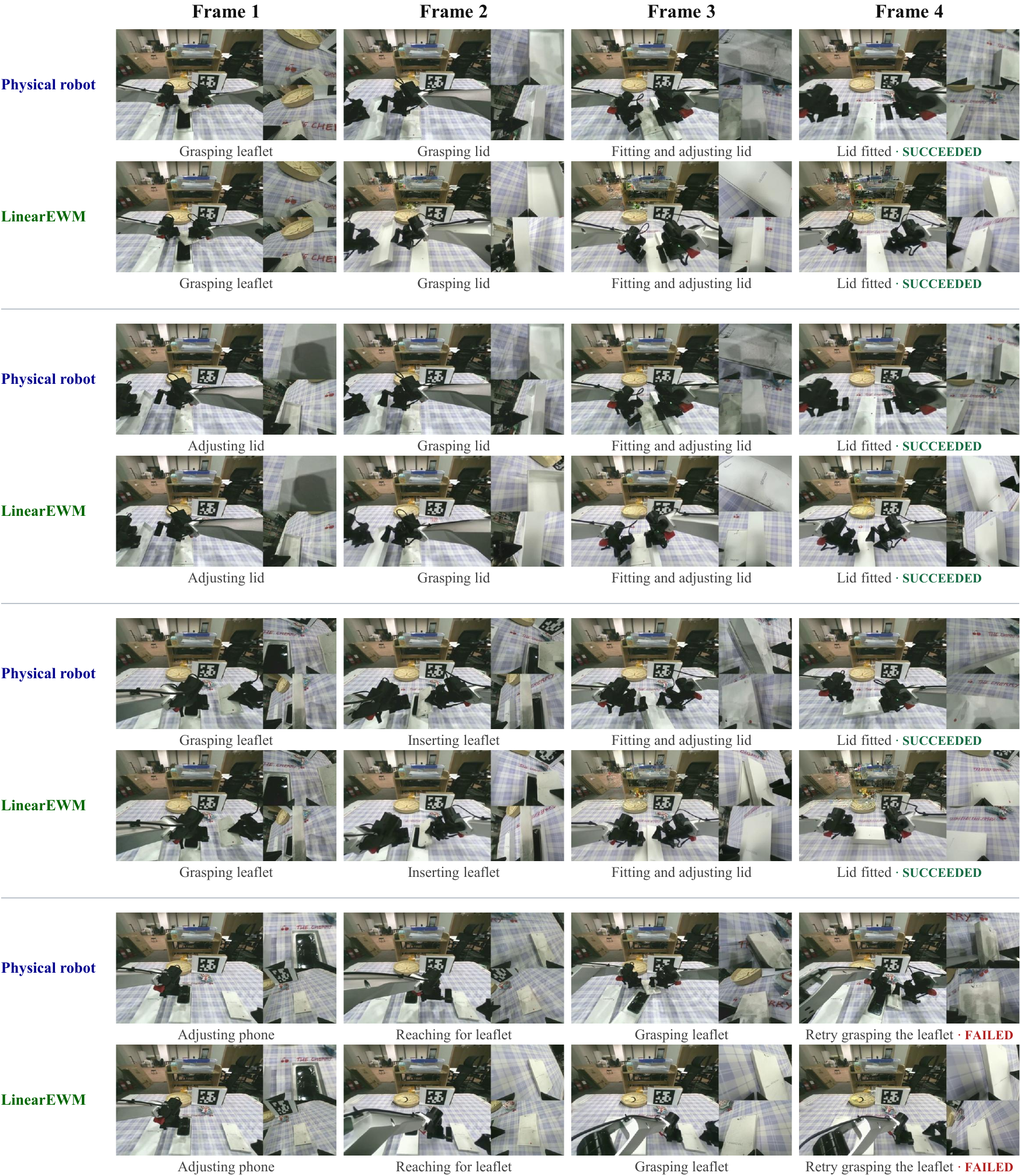}
  \captionsetup{skip=3pt,singlelinecheck=false}
  \caption{\textbf{Pack phone.} Selected frames from paired physical-robot and
   \method rollouts with a shared start frame. Both rollouts are judged
   successful in the top three pairs and failed in the bottom pair.}
  \label{fig:sup_selected_pack_phone}
\end{figure*}

Figures~\ref{fig:sup_selected_refill_printer}--\ref{fig:sup_selected_pack_phone}
show four paired physical and \method rollouts per task. From the same
initial observation, \method generates head and wrist videos that closely
match the manipulation stages visible in the physical recordings
(Table~\ref{tab:sup_progress_rubric}). These generated views provide the
reliable observations for closed-loop $\pi_{0.5}$ rollouts.
For a more detailed comparison, the supplementary video shows \method
rollouts alongside physical recordings with matched initial frames for all
three tasks.

\clearpage

\clearpage

\begingroup
\small
\setlength{\abovedisplayskip}{5pt plus 1pt minus 1pt}
\setlength{\belowdisplayskip}{5pt plus 1pt minus 1pt}
\setlength{\abovedisplayshortskip}{3pt plus 1pt minus 1pt}
\setlength{\belowdisplayshortskip}{4pt plus 1pt minus 1pt}
\setlength{\jot}{2pt}
\section{Derivation and Properties of Unified Robot Action Encoding}
\label{sec:sup_urae_geometry}

We derive the ray transforms and temporal packing in Eqs.~\eqref{eq:rape_cond}--\eqref{eq:mvplucker} and give their per-token computational cost.

\subsection{Coordinates and Action-Conditioned Rays}

Write \({}^{A}\!T_B\in\mathrm{SE}(3)\) for the transform from frame $B$
to frame $A$. Let $B$ be the robot base and $E_\tau^v$ the end-effector
frame of arm $v\in\{l,r\}$ at packed position
$j_\tau=\max\mathcal S_\tau$. The action $a_\tau^v$ is the arm's
seven-component EE14 entry at $j_\tau$. As in Eq.~\eqref{eq:rape_cond}, $\mathcal T$ maps its position
and orientation to \({}^{B}\!T_{E_\tau^v}\), and
\begin{equation}
\Delta A_\tau^v
=({}^{B}\!T_{E_0^v})^{-1}{}^{B}\!T_{E_\tau^v}
={}^{E_0^v}\!T_{E_\tau^v}.
\label{eq:sup_relative_action}
\end{equation}
The gripper command is handled separately. The main model uses
$C_\tau^v=E_\tau^v$ for the wrist pose. With a fixed hand--eye calibration,
the wrist pose generalizes to
\begin{equation}
{}^{E_0^v}\!T_{C_\tau^v}
=\Delta A_\tau^v\,{}^{E^v}\!T_{C^v}
=\begin{bmatrix}R_\tau^v&\mathbf c_\tau^v\\
\mathbf0^\top&1\end{bmatrix},
\label{eq:sup_action_camera}
\end{equation}
where \({}^{E^v}\!T_{C^v}=I\) for the main model.

For each PIP token $n$, unproject its grid location to a unit bearing
$\bar{\mathbf d}_n^v$ in wrist $v$. Its origin and direction in $E_0^v$
are $\mathbf c_\tau^v$ and $\mathbf z=R_\tau^v\bar{\mathbf d}_n^v$.
Let $\mathbf u_\tau^v$ be the wrist's $y$ axis in $E_0^v$. The ray
frame has rotation
\begin{equation}
\begin{aligned}
\mathbf x&=\frac{\mathbf u_\tau^v\times\mathbf z}
                    {\|\mathbf u_\tau^v\times\mathbf z\|_2},
& \mathbf y&=\mathbf z\times\mathbf x,\\
Q_{\tau,n}^v&=[\mathbf x,\mathbf y,\mathbf z].
\end{aligned}
\label{eq:sup_ray_basis}
\end{equation}
A forward-facing pinhole bearing has positive camera $z$ component, so
$\mathbf z$ and $\mathbf u_\tau^v$ are not parallel. The axes are
orthonormal with $\mathbf x\times\mathbf y=\mathbf z$, hence
$Q_{\tau,n}^v\in\mathrm{SO}(3)$. Inverting the pose of this ray frame in
$E_0^v$ gives the anchor-to-ray operator used in Eq.~\eqref{eq:rape_attn},
\begin{equation}
P_{\tau,n}^v=
\begin{bmatrix}Q_{\tau,n}^v&\mathbf c_\tau^v\\
\mathbf0^\top&1\end{bmatrix}^{-1}.
\label{eq:sup_ray_transform}
\end{equation}

\subsection{RPE: Relative Geometry Inside Attention}
\label{sec:sup_rpe}

For a head assigned to arm $v$, flatten $(\tau,n)$ to a single token
index and write $P_n=P_{\tau,n}^v$ with $\tau$ implicit. At head width
$d_h$, the $d_g=d_h/2$ geometric channels are grouped in fours.
As in Eq.~\eqref{eq:rape_attn}, $G_n=I_{d_g/4}\otimes P_n$ and
$\mathcal D_n=G_n\oplus\mathcal R_n^{-1}$, where $\mathcal R_n$ is
the orthogonal RoPE rotation on the remaining channels. Substituting
Eq.~\eqref{eq:rape_attn} into dense scaled dot-product attention gives
\begin{align}
\ell_{ij}
  &=\tilde{\mathbf q}_i^\top\tilde{\mathbf k}_j
   =\mathbf q_i^\top\mathcal D_i\mathcal D_j^{-1}\mathbf k_j,
\label{eq:sup_relative_score}\\
\alpha_{ij}
  &=\operatorname{softmax}_j(\ell_{ij}/\sqrt{d_h}),
\label{eq:sup_attention_weight}\\
\mathbf h_i
  &=\mathcal D_i\sum_j\alpha_{ij}\mathcal D_j^{-1}\mathbf v_j
    \nonumber\\
  &=\sum_j\alpha_{ij}\mathcal D_i\mathcal D_j^{-1}\mathbf v_j.
\label{eq:sup_rpe_output}
\end{align}
The geometric block of $\mathcal D_i\mathcal D_j^{-1}$ repeats
$P_iP_j^{-1}$, which maps the key's ray frame to the query's.
The RoPE block is $\mathcal R_i^\top\mathcal R_j$.

\paragraph{Invariance under a common coordinate change}
If the robot-base coordinates change by $U\in\mathrm{SE}(3)$, both
poses in Eq.~\eqref{eq:sup_relative_action} gain the same left
factor, which cancels because $(UA)^{-1}(UB)=A^{-1}B$. If the
anchor coordinates within one head change by $U$, each ray operator
is re-expressed as $P'_n=P_nU^{-1}$. Thus
\begin{equation}
P'_i(P'_j)^{-1}=P_iU^{-1}(P_jU^{-1})^{-1}=P_iP_j^{-1}.
\label{eq:sup_rpe_invariance}
\end{equation}
The cancellation holds for every geometric channel group. At fixed
projected features and token positions, both the logits and the RPE
output are invariant to this common change.

\paragraph{Dual-arm routing}
The disjoint left and right head groups use their assigned wrist
operator for every PIP token, including tokens in the other views.
Both groups attend over the full token sequence in one batched call.
Their outputs are concatenated before projection.

\subsection{Multiview Pl\"ucker Ray Fields}
\label{sec:sup_plucker}

For view $q\in\{h,l,r\}$, the reference frame is $F_h=C_0^h$ for the
head and $F_v=E_0^v$ for wrist $v$. Write $(R_j^q,\mathbf c_j^q)$
for the pose of its camera at frame $j$ in $F_q$. The head uses its
calibrated pose track, and the wrists use Eq.~\eqref{eq:sup_action_camera}
with the action at each frame.

Let $A_q$ be the affine map that places view $q$ on its PIP tile.
For a homogeneous PIP pixel $\widetilde{\mathbf u}$ in that tile,
map to native coordinates $\mathbf u_q=A_q^{-1}\widetilde{\mathbf u}$
with last coordinate one. Using the view's pinhole calibration $K_q$,
the bearing and the Pl\"ucker field in $F_q$ are
\begin{align}
\mathbf d_j^q
  &= R_j^q\frac{K_q^{-1}\mathbf u_q}{\|K_q^{-1}\mathbf u_q\|_2},
  &\|\mathbf d_j^q\|_2&=1,\nonumber\\
\boldsymbol\rho_j^q
  &=[\,\mathbf d_j^q,\;\mathbf c_j^q\times\mathbf d_j^q\,]\in\R^6 .
\label{eq:sup_plucker_definition}
\end{align}
This is Eq.~\eqref{eq:plucker} evaluated for each view and frame. The implementation
computes fields on the view grids and resizes them separately before
PIP tiling. The properties below concern the rays before this resampling.

\paragraph{Line invariance and reconstruction}
For an oriented line with $\mathbf m=\mathbf c\times\mathbf d$,
$(\mathbf c+\lambda\mathbf d)\times\mathbf d=\mathbf m$ for every
$\lambda\in\R$, and $\mathbf d^\top\mathbf m=0$. Conversely, the
vector triple-product identity gives
$\mathbf c_\perp=\mathbf d\times\mathbf m
=\mathbf c-\mathbf d(\mathbf d^\top\mathbf c)$ for unit $\mathbf d$.
Thus the line is $\mathbf c_\perp+\lambda\mathbf d$. Unit length fixes
the scale magnitude and the forward bearing fixes orientation.

\paragraph{Rigid-transform equivariance}
For $\mathbf x'=R\mathbf x+\mathbf t$ with $R\in\mathrm{SO}(3)$,
rotation preserves cross products. Hence
\begin{equation}
\mathbf d'=R\mathbf d,\qquad
\mathbf m'=R\mathbf m+\mathbf t\times(R\mathbf d).
\label{eq:sup_plucker_equivariance}
\end{equation}
Inter-view extrinsics use this rule to express rays in a common
reference for comparison. A small left-acting pose perturbation
$(\delta\mathbf t,\delta\boldsymbol\theta)$ gives, to first order,
\begin{equation}
\begin{aligned}
\delta\mathbf d&=\delta\boldsymbol\theta\times\mathbf d,\\
\delta\mathbf m&=\delta\boldsymbol\theta\times\mathbf m
                 +\delta\mathbf t\times\mathbf d.
\end{aligned}
\label{eq:sup_plucker_differential}
\end{equation}
Direction channels expose angular motion, while moment channels also
respond to translation transverse to the ray.

\paragraph{Cross-view incidence}
For two lines in a common frame, the scalar triple product gives
\begin{equation}
\begin{aligned}
\gamma_{ij}
  &=\mathbf d_i^\top\mathbf m_j+\mathbf d_j^\top\mathbf m_i\\
  &=(\mathbf c_i-\mathbf c_j)^\top
    (\mathbf d_i\times\mathbf d_j).
\end{aligned}
\label{eq:sup_reciprocal_product}
\end{equation}
For nonparallel directions, the displacement component along the
common normal gives the line distance
$|\gamma_{ij}|/\|\mathbf d_i\times\mathbf d_j\|_2$, which vanishes
exactly at intersection. The intersection lies on both forward
imaging rays when both depths are positive. For parallel
directions, $\gamma_{ij}=0$ regardless of distance, and the line
distance is $\|(\mathbf c_i-\mathbf c_j)\times\mathbf d_i\|_2$.

\paragraph{Temporal packing}
Let $b$ be the VAE temporal stride and $H_z,W_z$ the latent grid
dimensions. The six-channel PIP map at frame $j$ is $\boldsymbol\rho_j$.
As in Eq.~\eqref{eq:mvplucker}, $\mathcal J_\tau$ takes the packed positions in
$\mathcal S_\tau$ in order for $\tau>0$. For $\tau=0$, it takes
the anchor and up to $b-1$ earliest history positions. Each short
list repeats its last position to reach $b$. Thus
\begin{equation}
\boldsymbol\Phi_\tau=
\operatorname{Concat}_{j\in\mathcal J_\tau}\boldsymbol\rho_j
\in\R^{H_z\times W_z\times 6b}.
\label{eq:sup_temporal_packing}
\end{equation}
The shared $1{\times}1{\times}1$ encoder mixes the $6b$ channels at
each latent position.

\subsection{Why the Two Paths Are Complementary}

RPE uses the last pose of each slice to change token matching and
value transport. Multiview Pl\"ucker packs the intervening per-frame
rays into the corresponding PIP tiles. Two action sequences with
the same last pose in a slice give the same RPE condition there
but can give different packed ray fields. Both paths preserve the
number of video tokens.

\subsection{Linear Complexity of Geometric Encoding}
\label{sec:sup_urae_complexity}

Let $N$ count video tokens, $L$ count conditioned blocks, and $S$
count denoising steps. Fix the channel widths, head and view counts,
and VAE and patch strides. The number of raw ray samples per latent
token is then bounded, so ray construction and packing take
$\mathcal O(N)$ work and storage per input chunk. Repeating
$4\times4$ transforms costs $\mathcal O(Nd_g)$ per head. The ray
encoder and geometric projections also act independently at each
token, giving
\begin{equation}
T_{\mathrm{geom}}(N)=\mathcal O(SLN)
\label{eq:sup_urae_linear_complexity}
\end{equation}
for the denoising passes. This bound applies to the per-token geometric
operations. Figure~\ref{fig:inference_scaling} also shows that the measured denoising latency of
\method on the Sana Video~2.0 backbone grows approximately linearly over
the tested range of 8--88 future frames.

\par
\endgroup

\end{document}